\pdfoutput=1
\documentclass[11pt]{article}
\usepackage[margin=1in]{geometry}
\usepackage[T1]{fontenc}
\usepackage{palatino}
\usepackage{amsmath,amssymb,amsthm}
\usepackage{microtype}
\usepackage{booktabs}
\usepackage{array}
\usepackage{graphicx}
\usepackage{caption}
\usepackage{subcaption}
\usepackage{cite}
\usepackage{url}
\usepackage{xcolor}
\usepackage[colorlinks=true,linkcolor=black,citecolor=black,urlcolor=blue]{hyperref}
\usepackage{tikz}
\usetikzlibrary{calc,positioning,arrows.meta}
\usepackage{pgfplots}
\pgfplotsset{compat=1.18}
\usepackage{listings}

\lstdefinelanguage{Lean4}{
  morekeywords={def, theorem, structure, abbrev, namespace, end, import, where, if, then, else, by, let, fun, match, with, intro, exact, rw, simp, grind, omega, Prop, Nat, Rat, Bool, Fin},
  sensitive=true,
  morecomment=[l]{--},
  morecomment=[s]{/-}{-/},
  morestring=[b]",
}

\definecolor{nnvblue}{RGB}{37,99,235}
\definecolor{nnvgreen}{RGB}{22,128,72}
\definecolor{nnvamber}{RGB}{217,119,6}
\definecolor{nnvred}{RGB}{190,45,45}
\definecolor{nnvgray}{RGB}{75,85,99}

\tikzset{
  >=Stealth,
  input/.style={circle, draw=nnvgreen!85!black, fill=nnvgreen!12, thick, minimum size=0.62cm, inner sep=1pt, font=\small},
  hidden/.style={circle, draw=nnvamber!85!black, fill=nnvamber!14, thick, minimum size=0.62cm, inner sep=1pt, font=\small},
  output/.style={circle, draw=nnvred!85!black, fill=nnvred!12, thick, minimum size=0.62cm, inner sep=1pt, font=\small},
  gnode/.style={circle, draw=black!80, fill=white, thick, minimum size=0.65cm, inner sep=1pt, font=\small},
  gcover/.style={circle, draw=nnvblue!85!black, fill=nnvblue!16, thick, minimum size=0.65cm, inner sep=1pt, font=\small\bfseries},
  wlabel/.style={fill=white, inner sep=1.2pt, font=\scriptsize},
}

\makeatletter
\renewcommand{\sectionautorefname}{\S\@gobble}
\renewcommand{\subsectionautorefname}{\S\@gobble}
\renewcommand{\subsubsectionautorefname}{\S\@gobble}
\makeatother

\newtheorem{theorem}{Theorem}
\newtheorem{lemma}{Lemma}
\newtheorem{corollary}{Corollary}
\theoremstyle{definition}
\newtheorem{definition}{Definition}
\newtheorem{example}{Example}
\theoremstyle{remark}
\newtheorem{remark}{Remark}

\newcommand{\code}[1]{{\small\texttt{#1}}}
\newcommand{\relu}[1]{\mathrm{ReLU}\!\left(#1\right)}
\newcommand{\NP}{\mathsf{NP}}
\newcommand{\tool}{\texorpdfstring{\textup{\textsc{NeuralSAT}}}{NeuralSAT}}
\newcommand{\crown}{\texorpdfstring{\textup{\textsc{$\alpha\beta$-CROWN}}}{alpha-beta-CROWN}}
\newcommand{\reluplex}{\texorpdfstring{\textup{\textsc{Reluplex}}}{Reluplex}}
\newcommand{\lean}{\texorpdfstring{\textup{\textsc{Lean~4}}}{Lean 4}}
\newcommand{\cslib}{\texorpdfstring{\textup{\textsc{CSLib}}}{CSLib}}
\newcommand{\nnvprob}{\texorpdfstring{\textup{\textsc{ReLU-NNV}}}{ReLU-NNV}}
\newcommand{\tsat}{\texorpdfstring{\textup{\textsc{3-SAT}}}{3-SAT}}
\newcommand{\ilp}{\texorpdfstring{\textup{\textsc{0-1~ILP}}}{0-1 ILP}}
\newcommand{\vcover}{\texorpdfstring{\textup{\textsc{VertexCover}}}{VertexCover}}

\title{\textbf{Understanding the $\NP$-Completeness of ReLU Neural Network Verification:\\ Unified Reductions and Lean~4 Formalization}}
\author{ThanhVu Nguyen \\ {\small ROARS Lab at George Mason University}}
\date{}

\begin{document}
\maketitle

\begin{abstract}
Neural network verification (NNV) proves whether a trained network satisfies a formal input-output specification over a continuous region, yet deciding counterexample existence for feedforward ReLU networks is $\NP$-complete.
Establishing this result cleanly has proved subtle: the classic \tsat{} reduction of Katz et al.\ (2017) contained a discretization flaw admitting fractional ``phantom'' inputs (e.g., setting all variables to $0.5$).
To provide a mechanically checked foundation, we first refute the 2017 \reluplex{} constraints in \lean{} by showing that the all-$0.5$ input passes on every 3-CNF formula, including an unsatisfiable eight-clause formula.
Building on S\"alzer and Lange's 1-hidden-layer approach, we then rule out fractional inputs using a piecewise-linear \emph{tent} gadget that forces continuous inputs in $[0, 1]^n$ to be binary $\{0, 1\}^n$ with one unstable ReLU per variable.

Rather than stopping at a single \tsat{} reduction, we also formalize 1-hidden-layer reductions from \ilp{} (which fits neural networks naturally via linear inequalities over binary variables) and \vcover{} (whose sparse graph structure shows how fractional inputs fool LP relaxations).
We show that once the tent gadget enforces binary inputs, all three are exact instances of one \ilp{} construction, and admit a compact single-output form that strictly improves on S\"alzer and Lange's hidden width.
Presenting all three directly connects worst-case NNV hardness to distinct solver views: SAT/SMT case splitting, MILP integrality gaps, and triangle LP relaxations in Branch-and-Bound verifiers.
Our zero-dependency \lean{} formalization (1,328 lines, 63 theorems, zero \texttt{sorry}) verifies correctness and sizes for both output forms of all three reductions, along with the \reluplex{} constraint checks, and is independently re-checked by \code{lean4lean} and \code{nanoda}.
\end{abstract}

\section{Introduction}\label{sec:intro}

Deep neural networks (NNs) are increasingly deployed in safety-critical domains, e.g., autonomous driving, aircraft collision avoidance~\cite{julian2016policy}, and medical imaging.
Testing over finite datasets can uncover bugs, but it cannot prove safety across a continuous region with infinitely many points (e.g., all pixel perturbations inside a small $\epsilon$-ball).
Neural network verification (NNV) closes this gap by proving properties of neural networks, such as robustness and safety, over a continuous region.
Typically, NNV is encoded as a satisfiability query involving a network $N$ and a specification $\phi_{\text{in}} \implies \phi_{\text{out}}$ and an \texttt{unsat} result indicates that $N$ has $\phi$ and \texttt{sat} indicates that $N$ does not have $\phi$, and the satisfying assignments represent counterexample instances of $\phi$.

A foundational result in NNV is that verifying feedforward networks with ReLU activations ($\relu{x} = \max(0, x)$) is $\NP$-complete~\cite{katz2017reluplex,salzer2023reachability}.
We view a network as a numerical program built from affine (linear) transformations and ReLUs, which represent conditional statements.
Linear layers alone can be reasoned quickly but the ReLU branches, which are plentiful in deep networks, are the source of worst-case hardness.
This complexity barrier shapes modern verifiers such as \crown{}~\cite{wang2021beta} and \tool{}~\cite{duong2025neuralsat}, which pair fast abstractions~\cite{singh2019abstract} with exponential Branch-and-Bound (BaB) search over ReLU states in the annual Verification of Neural Networks Competition (VNN-COMP)~\cite{kaulen2025sixth,ladner2026seventh}.

Despite its central role in NNV, $\NP$-completeness has proved subtle to establish cleanly.
Katz et al.~\cite{katz2017reluplex} gave the classic \tsat{} reduction in the \reluplex{} paper, but S\"alzer and Lange~\cite{salzer2021reachability,salzer2023reachability} later found flaws in both its variable encoding (which let fractional ``phantom'' inputs such as $0.5$ fool clauses) and its $\NP$-membership witness-size sketch.
Because such complexity proofs can suffer from subtle errors, and with mechanical theorem proving techniques increasingly becoming standard for checking mathematical proofs, we formalize and verify the correctness of NNV's $\NP$-hardness reduction using the \lean{}~\cite{demoura2021lean4} proof assistant tool.

We first encoded the 2017 \reluplex{} discretization constraints in \lean{} and confirmed that their reverse direction (feasibility implies satisfiability) cannot be proved. In other words, had the work in \reluplex{} been checked in \lean{}, the flaw identified by S\"alzer and Lange would have blocked the proof.
In fact, we mechanically refute the 2017 constraints by showing that the all-$0.5$ input passes on every 3-CNF formula (extending S\"alzer and Lange's observation that the variable gadget accepts all of $[0, 1]$), including an unsatisfiable eight-clause formula.

To rule out such fractional inputs, we build on S\"alzer and Lange's 1-hidden-layer approach and design a piecewise-linear \emph{tent} gadget that forces continuous inputs in $[0, 1]^n$ to be binary $\{0, 1\}^n$ using one unstable ReLU per variable.
Using this gadget, we formalize a clean 1-hidden-layer \tsat{} reduction in \lean{}.

Next, rather than stopping at a single mechanized \tsat{} reduction (which already suffices for $\NP$-hardness), we formalize reductions from two additional $\NP$-complete problems: \ilp{} and \vcover{}.
Encoding Boolean logic into continuous ReLU arithmetic via \tsat{} can be error-prone (as the 2017 \reluplex{} flaw showed), whereas \ilp{} fits neural networks more naturally because it already uses linear inequalities over binary variables.
We also include \vcover{} because its graph structure differs from Boolean formulas and general linear systems, helping illuminate how sparse combinatorial constraints map onto ReLU networks (e.g., how fractional inputs fool LP relaxations).

When constructing these three reductions, however, we realized that once our tent gadget enforces binary inputs, the remaining constraints are linear.
Thus, after normalizing outputs to~$\le 0$, all three are exact instances of one \ilp{} construction: any polynomial-size family of $m$ linear inequalities over $n$ binary variables reduces to a 1-hidden-layer network with $2n$ ReLUs (or $n + m + 1$ for a single output).
We still present all three directly because each connects \nnvprob{} to a distinct solver view.
\tsat{} links unstable ReLUs to SAT/SMT case splitting (DPLL(T))~\cite{katz2017reluplex} and conflict learning (CDCL)~\cite{duong2025neuralsat}.
\ilp{} exposes the integrality gap behind MILP encodings~\cite{tjeng2019evaluating} and LP bounds in BaB verifiers~\cite{wang2021beta}.
\vcover{} gives a visual graph view with two-input edge checks and weights in $\{-2, 0, 1\}$.

Specifically, we make four contributions:
\begin{itemize}
  \item \textbf{Membership and tent discretization (\autoref{sec:prelim}--\autoref{sec:tent}):} We give a self-contained $\NP$-membership proof and a piecewise-linear \emph{tent} gadget that forces inputs in $[0, 1]^n$ to be binary $\{0, 1\}^n$ using one unstable ReLU per variable instead of two.
  \item \textbf{Unified 1-hidden-layer reductions (\autoref{sec:3sat}--\autoref{sec:vc}):} We prove polynomial-time reductions from \tsat{}, \ilp{}, and \vcover{} (noting that \tsat{} and \vcover{} are exact instances of the \ilp{} construction), with diagrams, worked examples, and a compact $(n + m + 1)$-ReLU single-output collapse ($n + k + 1$ for \tsat{}, improving on S\"alzer and Lange's $2n + k$).
  \item \textbf{Connection to BaB verifiers (\autoref{sec:comparison}):} We compare all three reductions and show algebraically why triangle LP relaxations collapse the tent penalty to zero, and why splitting one ReLU fixes its variable to $\{0, 1\}$ in an LP relaxation that includes the output constraints.
  \item \textbf{Zero-dependency \lean{} mechanization (\autoref{sec:lean}):} We formalize 1-hidden-layer unit-box networks (rational arithmetic, $\le 0$ outputs), the tent lemma, both output forms of all three reductions, the \ilp{} instance equalities, and the 2017/2022 \reluplex{} constraint checks in pure \lean{}~\cite{demoura2021lean4}.
\end{itemize}

\section{Preliminaries and Membership in \texorpdfstring{$\NP$}{NP}}\label{sec:prelim}

We now formalize the feedforward network model and the verification decision problem in the standard rational-parameter VNN-COMP setting~\cite{kaulen2025sixth}.
Each ReLU neuron $\relu{z} = \max(0, z)$ introduces a two-way branch (\code{if} $z \ge 0$ \code{then} $z$ \code{else} $0$), so composing many ReLUs can partition the input space into exponentially many linear regions.

\begin{definition}[Feedforward ReLU Network]\label{def:fnn}
A feedforward ReLU network $N : \mathbb{R}^n \to \mathbb{R}^m$ with $L \ge 1$ hidden layers is defined by rational weight matrices $W^{(\ell)} \in \mathbb{Q}^{d_\ell \times d_{\ell-1}}$ and bias vectors $b^{(\ell)} \in \mathbb{Q}^{d_\ell}$ for $\ell = 1, \dots, L+1$ (with $d_0 = n$ and $d_{L+1} = m$).
Given an input $x = h^{(0)} \in \mathbb{R}^n$, the network computes
\begin{equation}\label{eq:fnn}
h^{(\ell)} = \relu{W^{(\ell)} h^{(\ell-1)} + b^{(\ell)}} \quad (\ell = 1, \dots, L), \qquad N(x) = W^{(L+1)} h^{(L)} + b^{(L+1)},
\end{equation}
where $\relu{\cdot}$ is applied element-wise, i.e., $\relu{z}_j = \max(0, z_j)$.
\end{definition}

Starting from $x = h^{(0)}$, each hidden layer applies an affine map $W^{(\ell)} h^{(\ell-1)} + b^{(\ell)}$ and then zeros out negative entries via ReLU.
After the last hidden layer, one final affine layer (with no ReLU) produces the output vector $N(x)$.
We restrict weights and biases to rational numbers ($\mathbb{Q}$) because finite-precision trained networks (e.g., floating-point or quantized models in VNN-COMP) always have rational parameters.

\begin{definition}[The \nnvprob{} Decision Problem]\label{def:nnv}
An instance of \nnvprob{} consists of a feedforward ReLU network $N : \mathbb{R}^n \to \mathbb{R}^m$, a polyhedral input precondition $\phi_{\text{in}}(x)$ given by $A_{\text{in}} x \le c_{\text{in}}$, and a polyhedral unsafe output region $\psi_{\text{out}}(y)$ given by $A_{\text{out}} y \le c_{\text{out}}$ (all with rational entries, where $\psi_{\text{out}}$ represents the negated postcondition $\neg \phi_{\text{out}}$).
The problem asks whether there exists an input $x \in \mathbb{R}^n$ such that $\phi_{\text{in}}(x)$ and $\psi_{\text{out}}(N(x))$ both hold.
\end{definition}

Here, a \emph{polyhedral} region is the set of points satisfying a finite list of linear inequalities (e.g., an input box $0 \le x_i \le 1$ or an output threshold $y_1 \le 0$).
In other words, \nnvprob{} searches for a counterexample.
To prove that a network always outputs a safe score $y > 0$ on $[0, 1]^n$, we set $\psi_{\text{out}}$ to the unsafe condition $y \le 0$ and ask whether any violating input $x$ exists.
The network satisfies $\phi_{\text{in}} \implies \phi_{\text{out}}$ if and only if the \nnvprob{} instance has no solution (\texttt{unsat}).

Finding a counterexample is therefore $\NP$-complete, while proving safety (its complement) is $\mathsf{coNP}$-complete; following standard NNV usage, we refer to both as verification.
In multi-class robustness properties (where the true class must beat every other class), the unsafe region $\neg \phi_{\text{out}}$ is a finite disjunction of polyhedra; checking each disjunct yields one \nnvprob{} instance per disjunct, and $\NP$ membership still holds because the certificate can also name the violated disjunct.

As usual, polynomial time means polynomial in the bit-size $|I|$ of the input, i.e., the number of bits needed to write down the network's dimensions, rational weights, biases, and specification inequalities in binary.

To prove that \nnvprob{} is $\NP$-complete, we must show both membership in $\NP$ (\autoref{thm:in-np}) and $\NP$-hardness (\autoref{sec:3sat}--\autoref{sec:vc}).
At first glance, $\NP$ membership may look trivial: just guess a counterexample $x \in \mathbb{R}^n$ and evaluate $N(x)$.
However, a real input $x \in \mathbb{R}^n$ could be irrational or require exponentially many bits to write down.
Guessing $x$ directly is therefore incomplete without a witness-size bound.
Instead of guessing $x$ directly, \autoref{thm:in-np} guesses the \emph{discrete} active/inactive branch of every ReLU neuron, which reduces the check to a plain rational LP.

\begin{theorem}[Membership in $\NP$]\label{thm:in-np}
\nnvprob{} is in $\NP$.
\end{theorem}

\begin{proof}
Let $H = \sum_{\ell=1}^L d_\ell$ be the total number of hidden ReLU neurons in $N$.
A nondeterministic algorithm guesses a complete \emph{activation pattern} $\sigma \in \{0, 1\}^H$, assigning each hidden neuron $(\ell, j)$ to either its active branch ($\sigma_{\ell,j} = 1$) or its inactive branch ($\sigma_{\ell,j} = 0$).
This certificate takes one bit per hidden neuron, so its length is $H \le |I|$ bits.

Fixing $\sigma$ removes every ReLU non-linearity from~\autoref{eq:fnn}, turning the network into a straight-line linear system.
Let $z^{(\ell)} = W^{(\ell)} h^{(\ell-1)} + b^{(\ell)}$ denote the pre-activation vector at layer $\ell$.
For each hidden neuron $(\ell, j)$:
\begin{itemize}
  \item If $\sigma_{\ell,j} = 1$ (active), we enforce $z^{(\ell)}_j \ge 0$ and $h^{(\ell)}_j = z^{(\ell)}_j$.
  \item If $\sigma_{\ell,j} = 0$ (inactive), we enforce $z^{(\ell)}_j \le 0$ and $h^{(\ell)}_j = 0$.
\end{itemize}
Both branches agree at the boundary $z^{(\ell)}_j = 0$ (giving $h^{(\ell)}_j = 0$), so we only need closed inequalities ($\le$ and $\ge$) rather than strict ones.
We collect all input, hidden, and output variables into one vector $v = (h^{(0)}, h^{(1)}, \dots, h^{(L)}, y)$.
Adding $A_{\text{in}} h^{(0)} \le c_{\text{in}}$, $y = W^{(L+1)} h^{(L)} + b^{(L+1)}$, and $A_{\text{out}} y \le c_{\text{out}}$ (splitting each equality $a = b$ into $a \le b$ and $-a \le -b$) gives a rational linear system $M_\sigma v \le d_\sigma$ of bit-length polynomial in $|I|$.

By Khachiyan's ellipsoid theorem~\cite{khachiyan1979polynomial} (see also Schrijver~\cite{schrijver1986theory}), we can decide feasibility of $M_\sigma v \le d_\sigma$ in deterministic time polynomial in the bit-length of $(M_\sigma, d_\sigma)$.
Moreover, whenever $M_\sigma v \le d_\sigma$ has a real solution, standard polyhedral bounds~\cite{schrijver1986theory} guarantee a rational solution $v^*$ of polynomial bit-size (even if the region is unbounded and has no vertices).
The input $x^* = h^{(0)*}$ is then a valid rational counterexample of polynomial length.
Since $\bigcup_{\sigma \in \{0,1\}^H} \{v \mid M_\sigma v \le d_\sigma\}$ covers all exact executions of $N$, the \nnvprob{} instance is feasible if and only if some $\sigma \in \{0,1\}^H$ yields a feasible LP.
Hence \nnvprob{} is in $\NP$.
\end{proof}

\autoref{thm:in-np} yields two useful consequences.
First, it gives the polynomial witness bound missing from the original proof~\cite{katz2017reluplex}, which S\"alzer and Lange~\cite{salzer2023reachability} also establish.
Second, it shows that feasibility over $\mathbb{R}^n$ and $\mathbb{Q}^n$ coincide for rational-parameter ReLU networks, which justifies using exact rationals (\code{Rat}) in our \lean{} proofs (\autoref{sec:lean}).

\section{The Unified Building Block: The Tent Discretization Gadget}\label{sec:tent}

Every $\NP$-hardness reduction from a discrete problem (e.g., \tsat{}, \ilp{}, or \vcover{}) into a continuous ReLU network hits the same obstacle: a continuous input $x_i \in [0, 1]$ can take fractional values such as $x_i = 0.5$.
Without a strict penalty on fractional inputs, a verifier can exploit them to create ``phantom'' solutions that satisfy every output constraint without matching any valid discrete solution.

To rule out phantom solutions across all three reductions, we build a simple piecewise-linear \emph{tent} penalty $g(x)$ on $[0, 1]$.
Intuitively, $g(x)$ measures the distance from $x$ to the nearest binary endpoint ($0$ or $1$).
It equals $0$ at $x = 0$ and $x = 1$, and stays strictly positive for every fractional $0 < x < 1$.
Starting from the rising line $y = x$, we bend its slope down from $+1$ to $-1$ at the midpoint $x = \frac{1}{2}$ by subtracting $2\,\relu{x - \frac{1}{2}}$:
\begin{equation}\label{eq:tent}
g(x) \;=\; x - 2\,\relu{x - \tfrac{1}{2}} \;=\; \relu{x} - 2\,\relu{x - \tfrac{1}{2}}.
\end{equation}

The second equality in~\autoref{eq:tent} rewrites $x$ as $\relu{x}$ so the gadget fits in a pure feedforward network (\autoref{def:fnn}) with no skip connections.
Since the input box enforces $x_i \ge 0$, we have $\relu{x_i} = x_i$ everywhere on $[0, 1]$.
A pass-through neuron $h_i^+ = \relu{x_i}$ therefore carries $x_i$ unchanged into the output layer, giving us $g(x_i)$ in one hidden layer:
\begin{equation}\label{eq:tent-neurons}
h_i^+ = \relu{x_i}, \qquad h_i^- = \relu{x_i - \tfrac{1}{2}}, \qquad g(x_i) = h_i^+ - 2 h_i^-.
\end{equation}
The two hidden neurons split the work cleanly: $h_i^+$ is always active on $[0, 1]$ and acts as a linear wire that never branches, while $h_i^-$ is the only unstable ReLU, introducing a single bend at $x_i = \frac{1}{2}$.

\begin{figure}[htb]
\centering
\begin{minipage}[c]{0.44\textwidth}
\centering
\begin{tikzpicture}
\begin{axis}[
    width=2.3in, height=1.75in,
    axis x line=middle, axis y line=middle,
    axis line style={-Stealth, black!75},
    xlabel={$x_i$}, ylabel={$g(x_i)$},
    xlabel style={at={(ticklabel* cs:1.0)}, anchor=west, font=\small},
    ylabel style={at={(ticklabel* cs:1.0)}, anchor=south, font=\small},
    xtick={0, 0.5, 1}, ytick={0, 0.5},
    xmin=-0.1, xmax=1.18, ymin=-0.08, ymax=0.68,
    tick label style={font=\footnotesize},
    enlargelimits=false,
]
  \addplot[line width=1.6pt, nnvred, domain=0:0.5] {x};
  \addplot[line width=1.6pt, nnvred, domain=0.5:1] {1 - x};
  \fill[nnvgreen!85!black] (axis cs:0,0) circle (2.6pt);
  \fill[nnvgreen!85!black] (axis cs:1,0) circle (2.6pt);
  \fill[nnvamber!85!black] (axis cs:0.5,0.5) circle (2.4pt);
  \draw[dashed, nnvgray] (axis cs:0.5,0) -- (axis cs:0.5,0.5);
  \node[font=\scriptsize, nnvamber!85!black, anchor=west] at (axis cs:0.55,0.52) {max penalty $0.5$};
\end{axis}
\end{tikzpicture}
\caption*{(a) Tent penalty $g(x_i) = \min(x_i, 1-x_i)$ on $[0,1]$.}
\end{minipage}
\hfill
\begin{minipage}[c]{0.52\textwidth}
\centering
\begin{tikzpicture}[scale=0.95, transform shape, thick, ->]
  \node[input] (x) at (0, 0) {$x_i$};
  \node[hidden] (hp) at (2.4, 0.95) {$h_i^+$};
  \node[hidden] (hm) at (2.4, -0.95) {$h_i^-$};
  \node[output] (y) at (5.0, 0) {$g_i$};

  \draw (x) -- (hp) node[midway, wlabel] {$1$};
  \draw (x) -- (hm) node[midway, wlabel] {$1$};
  \draw (hp) -- (y) node[midway, wlabel] {$1$};
  \draw (hm) -- (y) node[midway, wlabel] {$-2$};

  \node[above=2pt, font=\scriptsize] at (hp.north) {$b=0$ (wire: $=x_i$)};
  \node[below=2pt, font=\scriptsize] at (hm.south) {$b=-\tfrac{1}{2}$ (bend at $\tfrac{1}{2}$)};
  \node[above=2pt, font=\scriptsize] at (y.north) {$b=0$};
\end{tikzpicture}
\caption*{(b) Pure 1-hidden-layer ReLU subnetwork for $g(x_i)$.}
\end{minipage}
\caption{The tent discretization gadget (\autoref{eq:tent}).
Left: $g(x_i) = \min(x_i, 1 - x_i)$ measures the distance to $\{0, 1\}$, hitting zero exclusively at the binary endpoints (green dots).
Right: implementing $g(x_i) = h_i^+ - 2h_i^-$ in one hidden layer with one always-active pass-through neuron $h_i^+$ and one unstable ReLU neuron $h_i^-$.}
\label{fig:tent}
\end{figure}

\autoref{fig:tent} shows both the tent curve and its 1-hidden-layer circuit.
Because every penalty $g(x_i)$ is non-negative on $[0, 1]$, fractional coordinates can never cancel each other out.
Summing $g(x_i)$ over all $n$ variables gives one scalar output $G(x) = \sum_{i=1}^n g(x_i)$ (the $\ell_1$ distance from $x$ to $\{0, 1\}^n$) that forces every coordinate to be binary at once.

\begin{lemma}[Exact Boolean Discretization]\label{lem:tent}
For any $x \in [0, 1]^n$, let $G(x) = \sum_{i=1}^n \bigl(\relu{x_i} - 2\,\relu{x_i - \frac{1}{2}}\bigr)$.
Then:
\begin{enumerate}
  \item $g(x_i) = \min(x_i, 1 - x_i) \ge 0$ for every $i \in \{1, \dots, n\}$, and $g(x_i) = 0 \iff x_i \in \{0, 1\}$.
  \item $G(x) \ge 0$ everywhere on $[0, 1]^n$, and $G(x) \le 0 \iff G(x) = 0 \iff x \in \{0, 1\}^n$.
\end{enumerate}
\end{lemma}

\begin{proof}
Fix any $x_i \in [0, 1]$, so $\relu{x_i} = x_i$.
If $0 \le x_i \le \frac{1}{2}$, then $x_i - \frac{1}{2} \le 0$, so $\relu{x_i - \frac{1}{2}} = 0$ and $g(x_i) = x_i = \min(x_i, 1 - x_i) \ge 0$, with $g(x_i) = 0 \iff x_i = 0$.
If $\frac{1}{2} < x_i \le 1$, then $x_i - \frac{1}{2} > 0$, so $\relu{x_i - \frac{1}{2}} = x_i - \frac{1}{2}$ and $g(x_i) = x_i - 2(x_i - \frac{1}{2}) = 1 - x_i = \min(x_i, 1 - x_i) \ge 0$, with $g(x_i) = 0 \iff x_i = 1$.
This proves (1).

For (2), $G(x) = \sum_{i=1}^n g(x_i)$ is a sum of non-negative numbers, so $G(x) \ge 0$.
A sum of non-negative numbers is at most $0$ if and only if every term equals $0$, which by (1) holds if and only if $x_i \in \{0, 1\}$ for every $i$.
\end{proof}

\begin{remark}[Integer parameters]\label{rem:integer-tent}
Since scaling a ReLU's input by $2$ scales its output by $2$, we have $2\,\relu{x_i - \frac{1}{2}} = \relu{2x_i - 1}$.
Thus we can implement the same tent with integer weights and biases by changing the shifted neuron's input weight to $2$, bias to $-1$, and output weight to $-1$.
This preserves the hidden layer width and every output under exact real arithmetic.
The \lean{} theorem \code{tent\_integer} proves the identity over $\mathbb{Q}$.
\end{remark}

A second payoff of~\autoref{eq:tent-neurons} is that the pass-through neurons $h_1^+, \dots, h_n^+$ already carry the exact values $x_1, \dots, x_n$ inside the hidden layer.
We can therefore compute any linear constraint on $x$ (e.g., a SAT clause sum, an ILP row, or a graph edge constraint) directly in the output layer with no extra hidden layers.

\section{Reduction I: \tsat{} to \nnvprob{}}\label{sec:3sat}

We first review the classic \tsat{} reductions by Katz et al.~\cite{katz2017reluplex} and S\"alzer and Lange~\cite{salzer2023reachability}, explain the phantom-solution pitfall, and then present our clean 1-hidden-layer reduction built from~\autoref{lem:tent}.

\subsection{Review of Katz et al.\ (2017) and S\"alzer--Lange (2023)}\label{sec:3sat-review}

An instance of \tsat{}~\cite{cook1971complexity,karp1972reducibility} is a propositional formula in conjunctive normal form, $\Phi = \bigwedge_{j=1}^k C_j$, over Boolean variables $x_1, \dots, x_n$, where each clause $C_j = (\ell_{j,1} \lor \ell_{j,2} \lor \ell_{j,3})$ is a disjunction (OR) of three literals ($\ell \in \{x_i, \neg x_i\}$).
The decision problem asks whether some \texttt{true}/\texttt{false} assignment makes at least one literal true in every clause.

In the appendix of the \reluplex{} paper, Katz et al.~\cite{katz2017reluplex} sketched a polynomial-time reduction from \tsat{} to \nnvprob{} using three separate subnetwork gadgets for a small parameter $\epsilon > 0$ (chosen with $\epsilon < \frac{1}{k+3}$ for $k$ clauses):
\begin{enumerate}
  \item \textbf{Variable gadgets:} Map each Boolean variable $x_i$ to a continuous input $x_i \in [0, 1]$ and compute $\relu{\epsilon - x_i} + \relu{x_i - 1 + \epsilon} \in [0, \epsilon]$, intended to push $x_i$ close to $0$ or $1$.
  \item \textbf{Clause (OR) gadgets:} Encode $x_i$ as $x_i$ and $\neg x_i$ as $1 - x_i$, set $s_j = \hat{\ell}_{j,1} + \hat{\ell}_{j,2} + \hat{\ell}_{j,3}$, and compute $1 - \relu{1 - s_j}$, which equals $1$ when at least one binary literal is true and $0$ otherwise.
  \item \textbf{Conjunction (AND) gadget:} Sum all $k$ clause outputs and require the total to lie in $[k(1 - \epsilon), k]$.
\end{enumerate}

\paragraph{The Phantom-Solution Pitfall}
S\"alzer and Lange~\cite{salzer2021reachability,salzer2023reachability} showed that translating Boolean logic into continuous real arithmetic is fragile (flagging discretization flaws in both Katz et al.~\cite{katz2017reluplex} and Ruan et al.~\cite{ruan2018reachability}).
Without an exact penalty forbidding fractional inputs, half-true literals can pool their weight to mimic a satisfied clause.
For example, consider $C_1 = (x_1 \lor \neg x_2 \lor x_3)$ encoded as $s_1 = x_1 + (1 - x_2) + x_3 \ge 1$.
At $(x_1, x_2, x_3) = (0.5, 1, 0.5)$, we get $s_1 = 0.5 + 0 + 0.5 = 1$, passing $s_1 \ge 1$ even though neither $x_1$ nor $x_3$ is actually true.

Worse still, setting every variable to $x_i = 0.5$ makes every positive and negated literal equal $0.5$.
Every 3-literal clause therefore sums to $1.5 \ge 1$ and outputs $1$, even on an unsatisfiable formula (e.g., all eight 3-clauses over $x_1, x_2, x_3$).
Meanwhile, for any $0 < \epsilon < \frac{1}{2}$, both terms of the 2017 variable gadget vanish at $x_i = 0.5$ (as S\"alzer and Lange observed, the gadget stays in $[0, \epsilon]$ on all of $[0, 1]$), so $x = (0.5, \dots, 0.5)$ satisfies all 2017 constraints on every 3-CNF formula.

The journal version~\cite{katz2022reluplex} repairs the variable gadget by requiring its output to lie in $[\frac{\epsilon}{2}, \epsilon]$, which holds on $[0, 1]$ if and only if $x_i \le \frac{\epsilon}{2}$ or $x_i \ge 1 - \frac{\epsilon}{2}$ (though it keeps the original $\NP$-membership sketch).
Paired with the clause-sum range $[k(1 - \epsilon), k]$, soundness still requires a small $\epsilon$ such as $\epsilon(k + 3) < 1$; simply requiring $0 < \epsilon < \frac{1}{2}$ lets $\epsilon = \frac{2}{5}$ accept the unsatisfiable eight-clause formula at $x = (0, 0, 0)$.
In~\autoref{sec:lean-reluplex}, we encode these constraints in \lean{}, mechanically refuting the 2017 reverse direction via the all-$0.5$ input on the eight-clause formula, verifying the $[\frac{\epsilon}{2}, \epsilon]$ gadget equivalence, and confirming both the $\epsilon = \frac{2}{5}$ counterexample and soundness under $\epsilon(k + 3) < 1$.

S\"alzer and Lange~\cite{salzer2023reachability} repaired both the $\NP$-membership proof (via rational LP solutions, as in~\autoref{thm:in-np}) and the \tsat{} reduction, and proved $\NP$-hardness for restricted architectures (\autoref{sec:related}).

\subsection{Clean 1-Hidden-Layer \tsat{} Reduction}\label{sec:3sat-clean}

Our 1-hidden-layer reduction splits the encoding into two sets of linear outputs built on the tent neurons.
Output $y_0$ sums the tent penalties so every continuous input $x_i \in [0, 1]$ must take a Boolean value ($0$ for \texttt{false}, $1$ for \texttt{true}).

Each clause output $y_j$ sums the arithmetic values of its three literals ($x_i$ for a positive literal, $1 - x_i$ for a negated literal) read directly from the pass-through neurons $h_i^+$.
Once every $x_i$ is binary, clause $C_j$ holds if and only if $y_j \ge 1$.
Specifically, each positive literal $x_i$ puts weight $+1$ on $h_i^+$, while each negated literal $\neg x_i$ puts weight $-1$ on $h_i^+$ and adds $+1$ to the output bias (making the bias of $y_j$ equal to its negated-literal count).
Because all clause checks are linear in $h_i^+$, no separate OR or AND hidden layers are needed.

Formally, given $\Phi = \bigwedge_{j=1}^k (\ell_{j,1} \lor \ell_{j,2} \lor \ell_{j,3})$ over $x_1, \dots, x_n$, we build $N_\Phi : \mathbb{R}^n \to \mathbb{R}^{k+1}$:
\begin{itemize}
  \item \textbf{Input precondition $\phi_{\text{in}}$:} $0 \le x_i \le 1$ for all $i \in \{1, \dots, n\}$.
  \item \textbf{Hidden layer ($2n$ ReLU neurons):} For each $i \in \{1, \dots, n\}$, set $h_i^+ = \relu{x_i}$ and $h_i^- = \relu{x_i - \frac{1}{2}}$.
  \item \textbf{Output layer ($k + 1$ neurons):} Set
  \begin{equation}\label{eq:3sat-out}
  y_0 = \sum_{i=1}^n (h_i^+ - 2 h_i^-), \qquad
  y_j = \hat{\ell}_{j,1} + \hat{\ell}_{j,2} + \hat{\ell}_{j,3} \quad (j = 1, \dots, k),
  \end{equation}
  where $\hat{\ell} = h_i^+$ if $\ell = x_i$ and $\hat{\ell} = 1 - h_i^+$ if $\ell = \neg x_i$ (if a variable repeats inside a clause, we sum its weights; with distinct variables per clause, all weights lie in $\{-2, -1, 0, 1\}$).
  \item \textbf{Target output region $\psi_{\text{out}}$:} $y_0 \le 0 \;\land\; \bigwedge_{j=1}^k (y_j \ge 1)$.
\end{itemize}

\begin{theorem}[Correctness of the \tsat{} Reduction]\label{thm:3sat}
The \tsat{} formula $\Phi$ is satisfiable if and only if $(N_\Phi, \phi_{\text{in}}, \psi_{\text{out}})$ is a feasible instance of \nnvprob{}.
Moreover, $N_\Phi$ has $1$ hidden layer, $2n$ ReLU neurons, $k + 1$ outputs, and $O(n + k)$ non-zero weights, so we can construct it in polynomial time.
\end{theorem}

\begin{proof}
$(\Rightarrow)$ Suppose a Boolean assignment $\tau : \{x_1, \dots, x_n\} \to \{0, 1\}$ satisfies $\Phi$.
Set $x_i = \tau(x_i) \in \{0, 1\}$.
Then $x \in [0, 1]^n$ satisfies $\phi_{\text{in}}$, $h_i^+ = x_i$, and by~\autoref{lem:tent}, $y_0 = G(x) = 0 \le 0$.
For each clause $C_j$, at least one literal evaluates to $1$ under $\tau$ and the other two are non-negative, so $y_j = \hat{\ell}_{j,1} + \hat{\ell}_{j,2} + \hat{\ell}_{j,3} \ge 1$, satisfying $\psi_{\text{out}}$.

$(\Leftarrow)$ Suppose $x \in [0, 1]^n$ satisfies $\psi_{\text{out}}(N_\Phi(x))$.
Because $y_0 = G(x) \le 0$, \autoref{lem:tent} forces $x \in \{0, 1\}^n$ (ruling out all fractional phantom points).
Define the Boolean assignment $\tau(x_i) = x_i$.
Since $h_i^+ = x_i \in \{0, 1\}$, each $\hat{\ell}_{j,r} \in \{0, 1\}$ equals the Boolean truth value of literal $\ell_{j,r}$ under $\tau$.
The constraint $y_j \ge 1$ therefore forces at least one literal in $C_j$ to be $1$, so $\tau$ satisfies every clause of $\Phi$.
\end{proof}

\paragraph{Relation to S\"alzer--Lange}
Our construction is a close variant of Theorem~4.2 of S\"alzer and Lange~\cite{salzer2023reachability}, which likewise outputs one literal sum per clause alongside a summed discretization penalty.
Their Boolean gadget is
\[
\mathit{bool}(x) = \relu{\tfrac{1}{2} - x} + \relu{x - \tfrac{1}{2}} - \tfrac{1}{2},
\]
which equals $-g(x)$ on $[0, 1]$.
Because both ReLUs in $\mathit{bool}(x)$ switch phase at $x = \frac{1}{2}$, their gadget uses two unstable neurons per variable on $[0, 1]$, whereas our tent replaces one of them with the always-active neuron $h_i^+$ (which also forwards $x_i$ to the output layer).

The two constructions also differ in their input domain and hidden nodes.
Theorem~4.2 of S\"alzer and Lange leaves the inputs unrestricted and forwards literals through identity nodes in the hidden layer (noting that their construction does not yield a pure ReLU network).
On the box $[0, 1]^n$, our pass-through neuron $h_i^+ = \relu{x_i}$ handles both forwarding and half of the tent, so the hidden layer is pure ReLU ($2n$ neurons, each reading one input with weight $1$), while the output layer remains affine as in~\autoref{def:fnn}.
Because every tent penalty is non-negative on $[0, 1]^n$, \autoref{lem:tent} ensures $y_0 \le 0$ holds if and only if every input is binary.

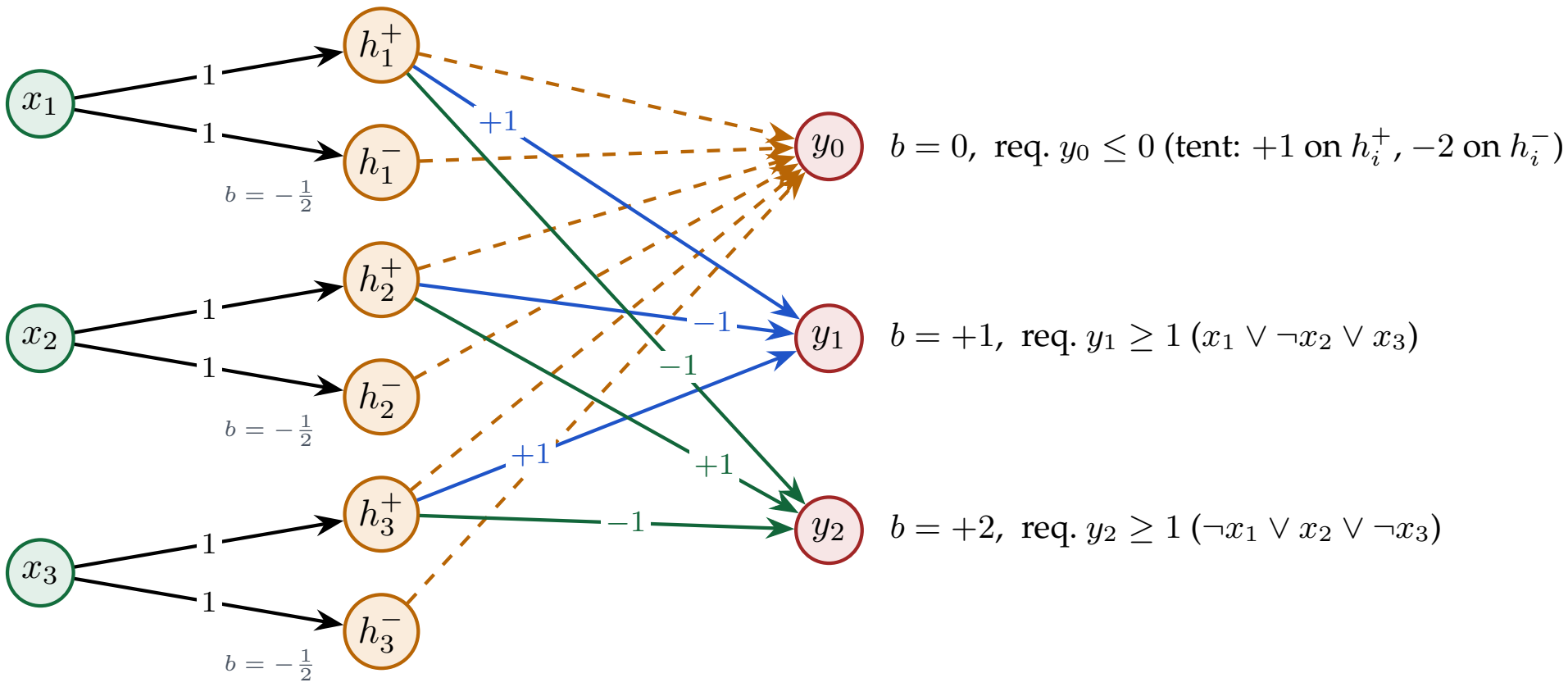
\begin{figure}[htb]
\centering
\begin{tikzpicture}[scale=0.86, transform shape, thick, ->]
  \node[input] (x1) at (0, 2.2) {$x_1$};
  \node[input] (x2) at (0, 0.0) {$x_2$};
  \node[input] (x3) at (0, -2.2) {$x_3$};

  \node[hidden] (h1p) at (3.2, 2.75) {$h_1^+$};
  \node[hidden] (h1m) at (3.2, 1.65) {$h_1^-$};
  \node[hidden] (h2p) at (3.2, 0.55) {$h_2^+$};
  \node[hidden] (h2m) at (3.2, -0.55) {$h_2^-$};
  \node[hidden] (h3p) at (3.2, -1.65) {$h_3^+$};
  \node[hidden] (h3m) at (3.2, -2.75) {$h_3^-$};

  \node[output] (y0) at (7.4, 1.8) {$y_0$};
  \node[output] (y1) at (7.4, 0.0) {$y_1$};
  \node[output] (y2) at (7.4, -1.8) {$y_2$};

  \foreach \x/\hp/\hm in {x1/h1p/h1m, x2/h2p/h2m, x3/h3p/h3m} {
    \draw (\x) -- (\hp) node[midway, wlabel] {$1$};
    \draw (\x) -- (\hm) node[midway, wlabel] {$1$};
  }
  \node[anchor=east, font=\tiny, nnvgray] at ([xshift=-3pt, yshift=-9pt]h1m.west) {$b=-\frac{1}{2}$};
  \node[anchor=east, font=\tiny, nnvgray] at ([xshift=-3pt, yshift=-9pt]h2m.west) {$b=-\frac{1}{2}$};
  \node[anchor=east, font=\tiny, nnvgray] at ([xshift=-3pt, yshift=-9pt]h3m.west) {$b=-\frac{1}{2}$};

  \foreach \hp/\hm in {h1p/h1m, h2p/h2m, h3p/h3m} {
    \draw[nnvamber!85!black, dashed] (\hp) -- (y0);
    \draw[nnvamber!85!black, dashed] (\hm) -- (y0);
  }

  \draw[nnvblue!85!black] (h1p) -- (y1) node[pos=0.22, wlabel] {$+1$};
  \draw[nnvblue!85!black] (h2p) -- (y1) node[pos=0.78, wlabel] {$-1$};
  \draw[nnvblue!85!black] (h3p) -- (y1) node[pos=0.30, wlabel] {$+1$};

  \draw[nnvgreen!80!black] (h1p) -- (y2) node[pos=0.68, wlabel] {$-1$};
  \draw[nnvgreen!80!black] (h2p) -- (y2) node[pos=0.78, wlabel] {$+1$};
  \draw[nnvgreen!80!black] (h3p) -- (y2) node[pos=0.55, wlabel] {$-1$};

  \node[right=3pt, font=\footnotesize, align=left] at (y0.east) {$b=0$,\; req.\ $y_0 \le 0$ (tent: $+1$ on $h_i^+$, $-2$ on $h_i^-$)};
  \node[right=3pt, font=\footnotesize, align=left] at (y1.east) {$b=+1$,\; req.\ $y_1 \ge 1$ ($x_1 \lor \neg x_2 \lor x_3$)};
  \node[right=3pt, font=\footnotesize, align=left] at (y2.east) {$b=+2$,\; req.\ $y_2 \ge 1$ ($\neg x_1 \lor x_2 \lor \neg x_3$)};
\end{tikzpicture}
\caption{1-hidden-layer ReLU network $N_\Phi$ for $\Phi = (x_1 \lor \neg x_2 \lor x_3) \land (\neg x_1 \lor x_2 \lor \neg x_3)$ (\autoref{ex:3sat}). Dashed amber edges carry weights $+1$ (from $h_i^+$) and $-2$ (from $h_i^-$) into the discretization output $y_0$. Solid blue and green edges encode clauses $C_1$ and $C_2$, with biases equal to their negated-literal counts ($+1$ and $+2$).}
\label{fig:3sat}
\end{figure}

\begin{example}[Worked \tsat{} Reduction]\label{ex:3sat}
Consider $\Phi = (x_1 \lor \neg x_2 \lor x_3) \land (\neg x_1 \lor x_2 \lor \neg x_3)$ ($n = 3, k = 2$), whose constructed network $N_\Phi$ appears in~\autoref{fig:3sat}.
Since $C_1$ has one negated literal and $C_2$ has two, their output biases are $+1$ and $+2$:
\[
y_0 = \sum_{i=1}^3 (h_i^+ - 2h_i^-), \qquad
y_1 = h_1^+ - h_2^+ + h_3^+ + 1, \qquad
y_2 = -h_1^+ + h_2^+ - h_3^+ + 2.
\]
\begin{itemize}
  \item \textbf{Valid Boolean assignment $(1, 1, 0)$:} Here $h^+ = (1, 1, 0)$ and $h^- = (0.5, 0.5, 0)$, giving $y_0 = 0 \le 0$, $y_1 = 1 - 1 + 0 + 1 = 1 \ge 1$, and $y_2 = -1 + 1 - 0 + 2 = 2 \ge 1$.
  Every target constraint holds, matching $(x_1, x_2, x_3) = (\texttt{true}, \texttt{true}, \texttt{false})$.
  \item \textbf{Phantom fractional point $(0.5, 1, 0.5)$:} Here $h^+ = (0.5, 1, 0.5)$ and $h^- = (0, 0.5, 0)$, giving $y_1 = 1 \ge 1$ and $y_2 = 2 \ge 1$ (so $x_1 = 0.5$ and $x_3 = 0.5$ pool together to cheat $C_1$).
  However, $y_0 = 0.5 + 0 + 0.5 = 1.0 > 0$, violating $y_0 \le 0$ and rejecting the phantom point.
\end{itemize}
\end{example}

\section{Reduction II: \ilp{} Feasibility to \nnvprob{}}\label{sec:ilp}

Whereas \tsat{} translates Boolean negation and disjunction into real arithmetic, \ilp{} feasibility is already expressed as linear inequalities over binary variables.
A \ilp{} is a linear program in which every variable is restricted to $\{0, 1\}$ (e.g., yes/no decisions such as selecting an item or flipping a switch).
Relaxing $x \in \{0, 1\}^n$ to $x \in [0, 1]^n$ yields a polynomial-time LP, whereas enforcing binary values makes feasibility $\NP$-complete.
Because an affine layer computes $Ax - b$ directly, bridging LP and \ilp{} requires only the tent gadget.
This complements the reverse MILP encoding of \nnvprob{}, which introduces one binary indicator variable per ReLU~\cite{tjeng2019evaluating}.

\begin{definition}[\ilp{} Feasibility]\label{def:ilp}
Given a rational matrix $A \in \mathbb{Q}^{m \times n}$ and vector $b \in \mathbb{Q}^m$, \ilp{} asks whether there exists a binary vector $x \in \{0, 1\}^n$ such that $A x \le b$.
\end{definition}

\ilp{} is one of Karp's original 21 $\NP$-complete problems~\cite{karp1972reducibility}, and it remains strongly $\NP$-complete even with small coefficients.
In particular, a \vcover{} instance on a simple graph with $n$ vertices and budget $0 \le k \le n$ (\autoref{sec:vc}) encodes directly using one binary variable per vertex, one inequality $-x_u - x_v \le -1$ per edge, and the budget constraint $\sum_v x_v \le k$.
Because the feasible vectors are exactly the incidence vectors of covers of size at most $k$, restricting $A_{r,i} \in \{-1, 0, 1\}$ and $b_r \in \{-1, k\}$ already suffices for strong $\NP$-hardness.

\subsection{1-Hidden-Layer Reduction and Single-Output Collapse}\label{sec:ilp-reduction}

Given $(A, b)$, we build $N_{A,b} : \mathbb{R}^n \to \mathbb{R}^{m+1}$ by wiring each row of $A$ straight into one output neuron reading the pass-through neurons $h_i^+$:
\begin{itemize}
  \item \textbf{Input precondition $\phi_{\text{in}}$:} $0 \le x_i \le 1$ for all $i \in \{1, \dots, n\}$.
  \item \textbf{Hidden layer ($2n$ ReLU neurons):} $h_i^+ = \relu{x_i}$ and $h_i^- = \relu{x_i - \frac{1}{2}}$ for $i = 1, \dots, n$.
  \item \textbf{Output layer ($m + 1$ neurons):}
  \begin{equation}\label{eq:ilp-out}
  y_0 = \sum_{i=1}^n (h_i^+ - 2 h_i^-), \qquad
  y_r = \sum_{i=1}^n A_{r,i} h_i^+ - b_r \quad (r = 1, \dots, m).
  \end{equation}
  \item \textbf{Target output region $\psi_{\text{out}}$:} $y_0 \le 0 \;\land\; \bigwedge_{r=1}^m (y_r \le 0)$.
\end{itemize}

\begin{theorem}[Correctness of the \ilp{} Reduction]\label{thm:ilp}
There exists $x \in \{0, 1\}^n$ satisfying $Ax \le b$ if and only if $(N_{A,b}, \phi_{\text{in}}, \psi_{\text{out}})$ is a feasible instance of \nnvprob{}.
The network $N_{A,b}$ has $1$ hidden layer, $2n$ ReLU neurons, $m + 1$ outputs, and polynomial size in $(A, b)$.
\end{theorem}

\begin{proof}
For any $x \in [0, 1]^n$, we have $h_i^+ = x_i$ for every $i$, so $y_r = (Ax)_r - b_r$ for every row $r = 1, \dots, m$.
Thus $y_r \le 0$ for all $r$ holds if and only if $Ax \le b$.
By~\autoref{lem:tent}, $y_0 = G(x) \le 0$ holds if and only if $x \in \{0, 1\}^n$.
Combining both equivalences gives an exact bijection between binary solutions of $Ax \le b$ and feasible inputs of $(N_{A,b}, \phi_{\text{in}}, \psi_{\text{out}})$.
\end{proof}

Some complexity formulations and benchmarks restrict the network to a single scalar output (e.g., one safety margin $z \le 0$) rather than $m + 1$ outputs.
We can collapse all $m + 1$ inequalities into one without losing equivalence.
For each row $y_r \le 0$, a ReLU neuron $u_r = \relu{y_r}$ measures its non-negative \emph{violation} ($0$ when satisfied, positive when violated), and we require $z = y_0 + \sum_{r=1}^m u_r \le 0$.

Moreover, because every $y_r(x)$ is affine in $x$ and $\sum_{i=1}^n x_i \ge 0$ on $[0, 1]^n$, we no longer need $n$ separate pass-through neurons $h_i^+ = \relu{x_i}$ in the single-output form.
One shared neuron $h_{\text{sum}} = \relu{\sum_{i=1}^n x_i}$ computes $\sum_{i=1}^n x_i$ directly, cutting the hidden width from $2n + m$ down to $n + m + 1$ ReLUs.

\begin{corollary}[Compact Single-Output Collapse]\label{cor:single-out}
Let $y_0 \ge 0$ and $y_1, \dots, y_m \in \mathbb{R}$.
Then
\begin{equation}\label{eq:single-out}
z \;=\; y_0 + \sum_{r=1}^m \relu{y_r} \;\le\; 0 \iff y_0 = 0 \;\land\; \forall r \in \{1, \dots, m\},\; y_r \le 0.
\end{equation}
For $x \in [0, 1]^n$, $y_0(x) = G(x)$ as in~\autoref{lem:tent}, and affine rows $y_1(x), \dots, y_m(x)$, placing $h_{\text{sum}} = \relu{\sum_{i=1}^n x_i}$, $h_i^- = \relu{x_i - \frac{1}{2}}$ ($1 \le i \le n$), and $u_r = \relu{y_r(x)}$ ($1 \le r \le m$) in a single hidden layer computes
\begin{equation}\label{eq:compact-single}
z(x) \;=\; \relu{\sum_{i=1}^n x_i} - 2\sum_{i=1}^n \relu{x_i - \tfrac{1}{2}} + \sum_{r=1}^m \relu{y_r(x)}
\end{equation}
using $n + m + 1$ hidden ReLUs, one output, and no skip connections.
\end{corollary}

\begin{proof}
Since $y_0 \ge 0$ and $\relu{y_r} \ge 0$ for every $r$, their sum $z$ is non-negative.
Hence $z \le 0$ holds if and only if every term is $0$, i.e., $y_0 = 0$ and $\relu{y_r} = 0$ (equivalently $y_r \le 0$) for all $r$.
For $x \in [0, 1]^n$, we have $\sum_{i=1}^n x_i \ge 0$, so $h_{\text{sum}} = \sum_{i=1}^n x_i = \sum_{i=1}^n \relu{x_i}$ and $h_{\text{sum}} - 2\sum_{i=1}^n h_i^- = G(x) \ge 0$ by~\autoref{lem:tent}.
Thus~\autoref{eq:compact-single} equals $G(x) + \sum_{r=1}^m \relu{y_r(x)}$ everywhere on $[0, 1]^n$, and every term is computed linearly from the single hidden layer of $1 + n + m$ ReLUs.
\end{proof}

\begin{remark}[General $L$-layer collapse]\label{rem:general-collapse}
For an arbitrary $L$-hidden-layer network with outputs $y_0 \ge 0$ and $y_1, \dots, y_m$, appending one hidden layer of $m + 1$ ReLUs ($u_0 = \relu{y_0} = y_0$ and $u_r = \relu{y_r}$) with output $z = u_0 + \sum_{r=1}^m u_r$ achieves the same single-output collapse without skip connections.
\end{remark}

For \tsat{}, \autoref{cor:single-out} uses $n + k + 1$ ReLUs for $n$ variables and $k$ clauses, strictly fewer than the $2n + k$ ReLUs in Theorem~4.1 of S\"alzer and Lange~\cite{salzer2023reachability} whenever $n \ge 2$ (whose output $y$ satisfies $z = \frac{n}{2} - y$ on $[0, 1]^n$).
Notice also that after normalizing constraints to $\le 0$, both the \tsat{} reduction (\autoref{sec:3sat-clean}) and the \vcover{} reduction (\autoref{sec:vc}) are exact instances of the \ilp{} construction above; we verify these instance equalities directly in \lean{} (\code{sat\_is\_ilp}, \code{sat\_single\_is\_ilp}, \code{vc\_multi\_is\_ilp}, and \code{vc\_is\_ilp}, \autoref{sec:lean}).

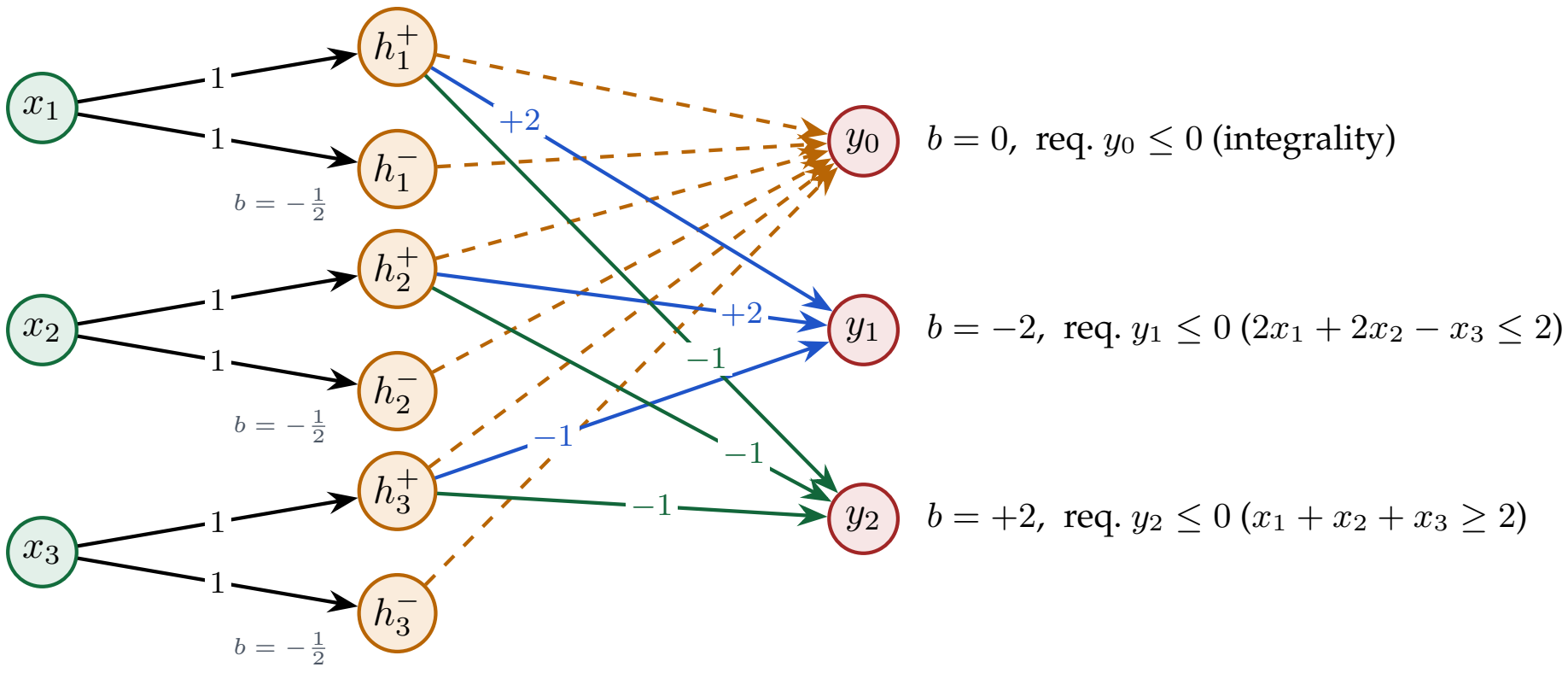
\begin{figure}[htb]
\centering
\begin{tikzpicture}[scale=0.86, transform shape, thick, ->]
  \node[input] (x1) at (0, 2.0) {$x_1$};
  \node[input] (x2) at (0, 0.0) {$x_2$};
  \node[input] (x3) at (0, -2.0) {$x_3$};

  \node[hidden] (h1p) at (3.2, 2.55) {$h_1^+$};
  \node[hidden] (h1m) at (3.2, 1.45) {$h_1^-$};
  \node[hidden] (h2p) at (3.2, 0.55) {$h_2^+$};
  \node[hidden] (h2m) at (3.2, -0.55) {$h_2^-$};
  \node[hidden] (h3p) at (3.2, -1.45) {$h_3^+$};
  \node[hidden] (h3m) at (3.2, -2.55) {$h_3^-$};

  \node[output] (y0) at (7.4, 1.7) {$y_0$};
  \node[output] (y1) at (7.4, 0.0) {$y_1$};
  \node[output] (y2) at (7.4, -1.7) {$y_2$};

  \foreach \x/\hp/\hm in {x1/h1p/h1m, x2/h2p/h2m, x3/h3p/h3m} {
    \draw (\x) -- (\hp) node[midway, wlabel] {$1$};
    \draw (\x) -- (\hm) node[midway, wlabel] {$1$};
  }
  \node[anchor=east, font=\tiny, nnvgray] at ([xshift=-3pt, yshift=-9pt]h1m.west) {$b=-\frac{1}{2}$};
  \node[anchor=east, font=\tiny, nnvgray] at ([xshift=-3pt, yshift=-9pt]h2m.west) {$b=-\frac{1}{2}$};
  \node[anchor=east, font=\tiny, nnvgray] at ([xshift=-3pt, yshift=-9pt]h3m.west) {$b=-\frac{1}{2}$};

  \foreach \hp/\hm in {h1p/h1m, h2p/h2m, h3p/h3m} {
    \draw[nnvamber!85!black, dashed] (\hp) -- (y0);
    \draw[nnvamber!85!black, dashed] (\hm) -- (y0);
  }

  \draw[nnvblue!85!black] (h1p) -- (y1) node[pos=0.22, wlabel] {$+2$};
  \draw[nnvblue!85!black] (h2p) -- (y1) node[pos=0.78, wlabel] {$+2$};
  \draw[nnvblue!85!black] (h3p) -- (y1) node[pos=0.30, wlabel] {$-1$};

  \draw[nnvgreen!80!black] (h1p) -- (y2) node[pos=0.68, wlabel] {$-1$};
  \draw[nnvgreen!80!black] (h2p) -- (y2) node[pos=0.78, wlabel] {$-1$};
  \draw[nnvgreen!80!black] (h3p) -- (y2) node[pos=0.55, wlabel] {$-1$};

  \node[right=3pt, font=\footnotesize, align=left] at (y0.east) {$b=0$,\; req.\ $y_0 \le 0$ (integrality)};
  \node[right=3pt, font=\footnotesize, align=left] at (y1.east) {$b=-2$,\; req.\ $y_1 \le 0$ ($2x_1 + 2x_2 - x_3 \le 2$)};
  \node[right=3pt, font=\footnotesize, align=left] at (y2.east) {$b=+2$,\; req.\ $y_2 \le 0$ ($x_1 + x_2 + x_3 \ge 2$)};
\end{tikzpicture}
\caption{1-hidden-layer ReLU network $N_{A,b}$ for the \ilp{} instance in~\autoref{ex:ilp}. Each row of $Ax \le b$ maps directly to output-layer weights and biases.}
\label{fig:ilp}
\end{figure}

\begin{example}[Worked \ilp{} Reduction]\label{ex:ilp}
Consider the 3-variable \ilp{} asking for $x \in \{0, 1\}^3$ satisfying
\[
2x_1 + 2x_2 - x_3 \le 2, \qquad -x_1 - x_2 - x_3 \le -2 \;\; (\text{i.e., } x_1 + x_2 + x_3 \ge 2).
\]
In plain terms, the second row asks us to pick at least two variables, while the first forbids picking both $x_1$ and $x_2$ (since $2 + 2 - x_3 \ge 3 > 2$).
\autoref{fig:ilp} shows $N_{A,b}$ with $y_1 = 2h_1^+ + 2h_2^+ - h_3^+ - 2$ and $y_2 = -h_1^+ - h_2^+ - h_3^+ + 2$.
\begin{itemize}
  \item \textbf{Valid binary solution $(1, 0, 1)$:} We get $y_0 = 0 \le 0$, $y_1 = 2 + 0 - 1 - 2 = -1 \le 0$, and $y_2 = -1 - 0 - 1 + 2 = 0 \le 0$.
  All constraints hold.
  \item \textbf{Fractional LP solution $(0.5, 0.5, 1)$:} Splitting the choice halfway between $x_1$ and $x_2$ passes both linear rows ($y_1 = -1 \le 0$ and $y_2 = 0 \le 0$).
  However, $y_0 = 0.5 + 0.5 + 0 = 1.0 > 0$, immediately rejecting the fractional solution.
\end{itemize}
\end{example}

\section{Reduction III: \vcover{} to \nnvprob{}}\label{sec:vc}

A problem is \emph{strongly} $\NP$-complete if it remains $\NP$-complete even when every number in the input is polynomially bounded (unlike, e.g., \textsc{Knapsack}, which dynamic programming solves in polynomial time when weights are small).
Both earlier reductions already establish strong $\NP$-completeness for \nnvprob{}: our \tsat{} network has constant weights and constant biases (magnitude at most $3$ and denominator at most $2$), while the cover instances of \ilp{} in~\autoref{sec:ilp} use matrix entries in $\{-1, 0, 1\}$ and right-hand sides in $\{-1, k\}$.
Replacing the tent with its integer form (\autoref{rem:integer-tent}) removes the fractional bias, showing that small integer parameters do not make exact verification over the reals tractable (assuming $\mathsf{P} \neq \NP$).

Presenting \vcover{} directly (as a concrete instance of the \ilp{} construction) gives a visual graph view of sparse two-variable constraints and a global budget.
Thinking of vertices as guards and edges as hallways, \vcover{} asks whether at most $k$ guards can watch every hallway.
Every weight in the resulting network lies in $\{-2, 0, 1\}$, while the budget bias $-k$ scales linearly with $k \le n$.
Unlike the \textsc{Set-Cover} reduction of Weng et al.~\cite{weng2018towards} (hardness of approximating minimum $\ell_1$ distortion, \autoref{sec:related}), our \vcover{} reduction targets exact 1-hidden-layer feasibility.

\begin{definition}[\vcover{}]\label{def:vc}
Let $G = (V, E)$ be a simple undirected graph (no self-loops) with $|V| = n$ and $|E| = m$, and let $k \in \{0, \dots, n\}$ be an integer budget.
\vcover{} asks whether there exists a subset $S \subseteq V$ of size $|S| \le k$ such that every edge $(u, v) \in E$ has at least one endpoint in $S$ (i.e., $u \in S$ or $v \in S$).
\end{definition}

\vcover{} is strongly $\NP$-complete~\cite{karp1972reducibility}.
Intuitively, we give the network one input $x_v \in [0, 1]$ per vertex ($x_v = 1$ places a guard at vertex $v$; $x_v = 0$ leaves it unguarded).
The output layer checks three things at once: every $x_v$ is binary ($y_0 \le 0$), we place at most $k$ guards ($\sum x_v \le k$), and every edge $(u, v)$ has at least one guard ($x_u + x_v \ge 1$).

Formally, we construct the 1-hidden-layer network $N_{G,k} : \mathbb{R}^n \to \mathbb{R}^{m+2}$ as follows:
\begin{itemize}
  \item \textbf{Input precondition $\phi_{\text{in}}$:} $0 \le x_v \le 1$ for all $v \in V$.
  \item \textbf{Hidden layer ($2n$ ReLU neurons):} $h_v^+ = \relu{x_v}$ and $h_v^- = \relu{x_v - \frac{1}{2}}$ for each $v \in V$.
  \item \textbf{Output layer ($m + 2$ neurons):}
  \begin{equation}\label{eq:vc-out}
  y_0 = \sum_{v \in V} (h_v^+ - 2 h_v^-), \qquad
  y_{\text{size}} = \sum_{v \in V} h_v^+ - k, \qquad
  y_e = h_u^+ + h_v^+ - 1 \quad (\forall\, e = (u, v) \in E).
  \end{equation}
  \item \textbf{Target output region $\psi_{\text{out}}$:} $y_0 \le 0 \;\land\; y_{\text{size}} \le 0 \;\land\; \bigwedge_{e \in E} (y_e \ge 0)$.
\end{itemize}
Applying~\autoref{cor:single-out} with $y_{\text{size}}$ and $-y_e = 1 - x_u - x_v$ inside the hidden layer gives a skip-free 1-hidden-layer single-output variant ($n + m + 2$ ReLUs, weights in $\{-2, -1, 0, 1\}$):
\[
z = \relu{\sum_{v \in V} x_v} - 2\sum_{v \in V} \relu{x_v - \tfrac{1}{2}} + \relu{\sum_{v \in V} x_v - k} + \sum_{e=(u,v) \in E} \relu{1 - x_u - x_v} \le 0.
\]

\begin{theorem}[Strong $\NP$-Completeness via \vcover{}]\label{thm:vc}
The graph $G$ has a vertex cover of size at most $k$ if and only if $(N_{G,k}, \phi_{\text{in}}, \psi_{\text{out}})$ is a feasible instance of \nnvprob{}.
The network $N_{G,k}$ has $1$ hidden layer, $2n$ ReLU neurons, $m + 2$ outputs, $O(n + m)$ non-zero weights, and every weight lies in $\{-2, 0, 1\}$ (constant magnitude independent of $n$ and $m$).
\end{theorem}

\begin{proof}
$(\Rightarrow)$ If $S \subseteq V$ is a vertex cover with $|S| \le k$, set $x_v = 1$ for $v \in S$ and $x_v = 0$ for $v \notin S$.
By~\autoref{lem:tent}, $y_0 = 0 \le 0$.
Since $h_v^+ = x_v$, we get $y_{\text{size}} = |S| - k \le 0$, and for every edge $e = (u, v) \in E$, at least one of $x_u, x_v$ is $1$, so $y_e = x_u + x_v - 1 \ge 0$.

$(\Leftarrow)$ Conversely, suppose $x \in [0, 1]^n$ satisfies $\psi_{\text{out}}(N_{G,k}(x))$.
Because $y_0 \le 0$, \autoref{lem:tent} forces $x \in \{0, 1\}^n$.
Let $S = \{v \in V \mid x_v = 1\}$.
Then $|S| = \sum_{v \in V} x_v = y_{\text{size}} + k \le k$.
For every edge $e = (u, v) \in E$, $y_e \ge 0$ implies $x_u + x_v \ge 1$; since $x_u, x_v \in \{0, 1\}$, at least one endpoint lies in $S$.
Thus $S$ is a valid vertex cover of size at most $k$.
Because \vcover{} is strongly $\NP$-complete, every weight in $N_{G,k}$ lies in $\{-2, 0, 1\}$, and every bias lies in $\{-\frac{1}{2}, 0, -1, -k\}$ with $0 \le k \le n$, \nnvprob{} is strongly $\NP$-complete.
\end{proof}

\begin{figure}[htb]
\centering
\begin{minipage}[c]{0.34\textwidth}
\centering
\begin{tikzpicture}[scale=0.95, transform shape, thick]
  \node[gnode] (v1) at (0, 1.5) {$v_1$};
  \node[gcover] (v2) at (-1.3, 0) {$v_2$};
  \node[gcover] (v3) at (1.3, 0) {$v_3$};
  \node[gnode] (v4) at (0, -1.5) {$v_4$};

  \draw[black!75] (v1) -- (v2) node[midway, above left, font=\scriptsize] {$e_1$};
  \draw[black!75] (v1) -- (v3) node[midway, above right, font=\scriptsize] {$e_2$};
  \draw[black!75] (v2) -- (v3) node[midway, above, font=\scriptsize] {$e_3$};
  \draw[black!75] (v2) -- (v4) node[midway, below left, font=\scriptsize] {$e_4$};
  \draw[black!75] (v3) -- (v4) node[midway, below right, font=\scriptsize] {$e_5$};
\end{tikzpicture}
\caption*{(a) Diamond graph $G$ ($k=2$); cover $S=\{v_2, v_3\}$ shaded blue.}
\end{minipage}
\hfill
\begin{minipage}[c]{0.63\textwidth}
\centering
\begin{tikzpicture}[scale=0.78, transform shape, thick, ->]
  \node[input] (x1) at (0, 2.4) {$x_1$};
  \node[input] (x2) at (0, 0.8) {$x_2$};
  \node[input] (x3) at (0, -0.8) {$x_3$};
  \node[input] (x4) at (0, -2.4) {$x_4$};

  \node[hidden] (h1) at (2.8, 2.4) {$h_1^\pm$};
  \node[hidden] (h2) at (2.8, 0.8) {$h_2^\pm$};
  \node[hidden] (h3) at (2.8, -0.8) {$h_3^\pm$};
  \node[hidden] (h4) at (2.8, -2.4) {$h_4^\pm$};

  \node[output] (y0) at (6.4, 2.5) {$y_0$};
  \node[output] (ys) at (6.4, 1.3) {$y_{\text{sz}}$};
  \node[output] (e1) at (6.4, 0.2) {$y_{e_1}$};
  \node[output] (e2) at (6.4, -0.7) {$y_{e_2}$};
  \node[output] (e3) at (6.4, -1.6) {$y_{e_3}$};
  \node[output] (e4) at (6.4, -2.5) {$y_{e_4}$};
  \node[output] (e5) at (6.4, -3.4) {$y_{e_5}$};

  \foreach \x/\h in {x1/h1, x2/h2, x3/h3, x4/h4} {
    \draw (\x) -- (\h) node[midway, wlabel] {$1$};
    \draw[nnvamber!85!black, dashed] (\h) -- (y0);
    \draw[nnvgray] (\h) -- (ys);
  }
  \draw[nnvblue!85!black] (h1) -- (e1); \draw[nnvblue!85!black] (h2) -- (e1);
  \draw[nnvblue!85!black] (h1) -- (e2); \draw[nnvblue!85!black] (h3) -- (e2);
  \draw[nnvblue!85!black] (h2) -- (e3); \draw[nnvblue!85!black] (h3) -- (e3);
  \draw[nnvblue!85!black] (h2) -- (e4); \draw[nnvblue!85!black] (h4) -- (e4);
  \draw[nnvblue!85!black] (h3) -- (e5); \draw[nnvblue!85!black] (h4) -- (e5);

  \node[right=2pt, font=\scriptsize] at (y0.east) {$\le 0$ (tent)};
  \node[right=2pt, font=\scriptsize] at (ys.east) {$\le 0$ ($b=-2$)};
  \node[right=2pt, font=\scriptsize] at (e1.east) {$\ge 0$ ($b=-1$)};
  \node[right=2pt, font=\scriptsize] at (e2.east) {$\ge 0$ ($b=-1$)};
  \node[right=2pt, font=\scriptsize] at (e3.east) {$\ge 0$ ($b=-1$)};
  \node[right=2pt, font=\scriptsize] at (e4.east) {$\ge 0$ ($b=-1$)};
  \node[right=2pt, font=\scriptsize] at (e5.east) {$\ge 0$ ($b=-1$)};
\end{tikzpicture}
\caption*{(b) Constructed network $N_{G,2}$ (each $h_i^\pm$ denotes the pair $h_i^+, h_i^-$).}
\end{minipage}
\caption{The \vcover{} reduction (\autoref{ex:vc}).
Left: diamond graph $G$ with optimal vertex cover $S = \{v_2, v_3\}$.
Right: 1-hidden-layer network $N_{G,2}$ encoding integrality ($y_0$), budget ($y_{\text{sz}} = y_{\text{size}}$), and all five edge constraints ($y_{e_1}, \dots, y_{e_5}$).}
\label{fig:vc}
\end{figure}

\begin{example}[Worked \vcover{} Reduction]\label{ex:vc}
Consider the 4-vertex, 5-edge diamond graph $G$ in~\autoref{fig:vc}(a).
\begin{itemize}
  \item \textbf{Valid vertex cover ($k = 2$, $S = \{v_2, v_3\}$, i.e., $x = (0, 1, 1, 0)$):} We get $y_0 = 0 \le 0$, $y_{\text{size}} = 2 - 2 = 0 \le 0$, and $y_{e_1} = 0, y_{e_2} = 0, y_{e_3} = 1, y_{e_4} = 0, y_{e_5} = 0$ (all $\ge 0$).
  Every edge is watched by at least one guard, so the instance is feasible.
  \item \textbf{Half-integral LP relaxation ($k = 2$, $x = (0.5, 0.5, 0.5, 0.5)$):} Placing half a guard on every vertex satisfies the budget ($y_{\text{size}} = 4 \cdot 0.5 - 2 = 0$) and every edge ($y_{e_r} = 0.5 + 0.5 - 1 = 0$), \emph{but} $y_0 = 4 \cdot 0.5 = 2.0 > 0$, immediately catching the invalid fractional cover.
  \item \textbf{Infeasible budget ($k = 1$):} Every vertex in $G$ touches at most three of the five edges, so no single vertex can cover all five; hence $N_{G,1}$ has no feasible input in $[0, 1]^4$ (\texttt{unsat}).
\end{itemize}
\end{example}

\section{Comparison and Connection to BaB Verifiers}\label{sec:comparison}

\begin{table}[htb]
\centering
\caption{Comparison of the three 1-hidden-layer reductions using the tent gadget.
\tsat{} assumes distinct variables per clause (with repeated literals, weights have magnitude at most $3$).
Single-output ReLU counts use the compact collapse (\autoref{cor:single-out}), adding weight $-1$ per edge endpoint in \vcover{}.}
\label{tab:compare}
\footnotesize
\resizebox{\linewidth}{!}{%
\begin{tabular}{lccccl}
\toprule
\textbf{Source Problem} & \textbf{ReLUs (Multi / Single)} & \textbf{Weights (Multi)} & \textbf{Biases (Multi)} & \textbf{Strong $\NP$?} & \textbf{Primary View} \\
\midrule
\tsat{} ($n$ vars, $k$ clauses) & $2n$ / $n + k + 1$ & $\{-2, -1, 0, 1\}$ & $\{-\frac{1}{2}, 0, 1, 2, 3\}$ & Yes & Boolean; links to SAT/SMT \\
\ilp{} ($n$ vars, $m$ rows) & $2n$ / $n + m + 1$ & $\{A_{r,i}\}_{r,i} \cup \{-2, 0, 1\}$ & $\{-b_r\}_r \cup \{-\frac{1}{2}, 0\}$ & Yes (cover rows) & General form; mirrors MILP \\
\vcover{} ($n$ verts, $m$ edges) & $2n$ / $n + m + 2$ & $\{-2, 0, 1\}$ & $\{-\frac{1}{2}, 0, -1, -k\}$ & Yes & Visual graph; 2-input edge checks \\
\bottomrule
\end{tabular}%
}
\end{table}

\autoref{tab:compare} compares all three constructions.
As shown in~\autoref{sec:ilp-reduction}, \tsat{} and \vcover{} are exact instances of the \ilp{} construction after normalizing outputs to $\le 0$, so any polynomial-size 0-1 linear inequality family reduces in the same way.
Even so, viewing the same construction through all three lenses highlights complementary solver perspectives:
\begin{itemize}
  \item \textbf{Logical view (\tsat{}):} Casts ReLU activation patterns as Boolean truth assignments, directly linking \nnvprob{} to SAT/SMT verifiers such as \reluplex{}~\cite{katz2017reluplex} and conflict-learning verifiers such as \tool{}~\cite{duong2025neuralsat}.
  \item \textbf{Polyhedral view (\ilp{}):} Treats the network as linear inequalities plus binary integrality, showing why \nnvprob{} and MILP~\cite{tjeng2019evaluating} are two encodings of the same combinatorial core.
  \item \textbf{Graph view (\vcover{}):} Specializes arbitrary matrices to sparse two-variable edge checks and one budget bound, giving a visual graph model with weights in $\{-2, 0, 1\}$ (though the budget bias $-k$ grows with $k$; \tsat{} achieves both constant weights and constant biases).
\end{itemize}

\begin{figure}[htb]
\centering
\begin{minipage}[c]{0.47\textwidth}
\centering
\begin{tikzpicture}
\begin{axis}[
    width=2.35in, height=1.8in,
    axis x line=middle, axis y line=middle,
    axis line style={-Stealth, black!75},
    xlabel={$x_i$}, ylabel={$h_i^-$},
    xlabel style={at={(ticklabel* cs:1.0)}, anchor=west, font=\small},
    ylabel style={at={(ticklabel* cs:1.0)}, anchor=south, font=\small},
    xtick={0, 0.5, 1}, ytick={0, 0.25, 0.5},
    xmin=-0.08, xmax=1.16, ymin=-0.08, ymax=0.64,
    tick label style={font=\footnotesize},
    enlargelimits=false,
]
  \fill[nnvblue!12] (axis cs:0,0) -- (axis cs:0.5,0) -- (axis cs:1,0.5) -- cycle;
  \addplot[line width=1.5pt, nnvred, domain=0:0.5] {0};
  \addplot[line width=1.5pt, nnvred, domain=0.5:1] {x - 0.5};
  \addplot[line width=1.3pt, nnvblue!85!black, dashed, domain=0:1] {0.5*x};
  \draw[dotted, nnvgray] (axis cs:0.5,0) -- (axis cs:0.5,0.25);
  \fill[nnvamber!85!black] (axis cs:0.5,0.25) circle (2.4pt);
  \node[font=\scriptsize, nnvblue!85!black, anchor=south east] at (axis cs:0.86,0.45) {$h_i^- \le \tfrac{1}{2}x_i$};
  \node[font=\scriptsize, nnvred!85!black, anchor=north west] at (axis cs:0.68,0.18) {exact};
  \node[font=\scriptsize, nnvamber!85!black, anchor=south east] at (axis cs:0.47,0.26) {$(0.5, 0.25)$};
\end{axis}
\end{tikzpicture}
\caption*{(a) Triangle LP relaxation of $h_i^- = \relu{x_i - \frac{1}{2}}$.}
\end{minipage}
\hfill
\begin{minipage}[c]{0.47\textwidth}
\centering
\begin{tikzpicture}
\begin{axis}[
    width=2.35in, height=1.8in,
    axis x line=middle, axis y line=middle,
    axis line style={-Stealth, black!75},
    xlabel={$x_i$}, ylabel={$g_{\text{rel}}(x_i)$},
    xlabel style={at={(ticklabel* cs:1.0)}, anchor=west, font=\small},
    ylabel style={at={(ticklabel* cs:1.0)}, anchor=south, font=\small},
    xtick={0, 0.5, 1}, ytick={0, 0.5},
    xmin=-0.08, xmax=1.16, ymin=-0.08, ymax=0.64,
    tick label style={font=\footnotesize},
    enlargelimits=false,
]
  \fill[nnvblue!12] (axis cs:0,0) -- (axis cs:0.5,0.5) -- (axis cs:1,0) -- cycle;
  \addplot[line width=1.5pt, nnvred, domain=0:0.5] {x};
  \addplot[line width=1.5pt, nnvred, domain=0.5:1] {1 - x};
  \addplot[line width=1.5pt, nnvblue!85!black, dashed, domain=0:1] {0};
  \draw[dotted, nnvgray, thick] (axis cs:0.5,0) -- (axis cs:0.5,0.56);
  \fill[nnvgreen!85!black] (axis cs:0,0) circle (2.5pt);
  \fill[nnvgreen!85!black] (axis cs:1,0) circle (2.5pt);
  \fill[nnvamber!85!black] (axis cs:0.5,0) circle (2.4pt);
  \node[font=\scriptsize, nnvgray, anchor=south] at (axis cs:0.5,0.55) {split $h_i^-$};
  \node[font=\scriptsize, nnvblue!85!black, fill=nnvblue!12, inner sep=1pt, anchor=south] at (axis cs:0.5,0.06) {$g_{\text{rel}} = 0$};
\end{axis}
\end{tikzpicture}
\caption*{(b) Resulting convex hull of $g(x_i) = x_i - 2h_i^-$.}
\end{minipage}
\caption{Effect of triangle LP relaxation and ReLU branching on the tent gadget.
Left: relaxing $h_i^- = \relu{x_i - \frac{1}{2}}$ on $[0, 1]$ admits the upper edge $h_i^- = \frac{1}{2}x_i$ (dashed blue), including $(0.5, 0.25)$.
Right: substituting $h_i^- = \frac{1}{2}x_i$ into $x_i - 2h_i^-$ collapses the penalty to $0$ everywhere on $[0, 1]$.
Splitting $h_i^-$ at $x_i = \frac{1}{2}$ restores the exact red lines and forces $x_i \in \{0, 1\}$.}
\label{fig:relax}
\end{figure}

\paragraph{Connection to Practical NNV Tools}
All three reductions expose a core bottleneck faced by practical verifiers~\cite{wang2021beta,duong2025neuralsat}.
Tools such as \crown{} and \tool{} first replace each unstable ReLU with a convex relaxation, splitting the neuron into active and inactive cases only when the relaxation is too loose.
The tightest single-neuron convex relaxation is a triangle, and faster abstract domains such as DeepPoly~\cite{singh2019abstract} keep only one of its two lower bounds, so they admit every spurious point discussed below.

On $x_i \in [0, 1]$, the pass-through neuron $h_i^+ = \relu{x_i}$ is always active ($h_i^+ = x_i$).
By contrast, $h_i^- = \relu{x_i - \frac{1}{2}}$ crosses zero and relaxes to a triangle bounded below by $h_i^- \ge 0$ and $h_i^- \ge x_i - \frac{1}{2}$, and above by the line connecting $(0, 0)$ and $(1, \frac{1}{2})$, namely $h_i^- \le \frac{1}{2} x_i$ (\autoref{fig:relax}(a)).
Along the upper edge $h_i^- = \frac{1}{2} x_i$, the relaxed tent penalty vanishes:
\[
g_{\text{rel}}(x_i) \;=\; h_i^+ - 2 h_i^- \;=\; x_i - 2\left(\tfrac{1}{2} x_i\right) \;=\; 0 \qquad \text{for every } x_i \in [0, 1].
\]
Thus, the triangle relaxation collapses the tent penalty to zero across the entire unit interval (\autoref{fig:relax}(b)).

For example, consider \vcover{} on the 4-vertex complete graph $K_4$ (all six pairs connected) with budget $k = 2$.
No two vertices can cover all six edges (the two unchosen vertices always share an uncovered edge), so $N_{K_4, 2}$ is safe (\texttt{unsat}).
Yet under the triangle relaxation, $x = (0.5, 0.5, 0.5, 0.5)$ with $h_v^- = 0.25$ yields $y_0 = 0$, $y_{\text{size}} = 0$, and $y_e = 0$ for every edge, giving the LP solver a spurious counterexample.

At the same time, $h_i^- \le \frac{1}{2} x_i$ still guarantees $g_{\text{rel}}(x_i) = x_i - 2h_i^- \ge 0$ for every coordinate $i$.
In an LP relaxation that includes the output constraint $y_0 \le 0$ alongside the input box, splitting a single unstable neuron $h_v^-$ restores exactness for variable $v$ (pure forward bound propagation over the input box alone does not tighten $x_v$ this way):
\begin{itemize}
  \item \textbf{Inactive branch ($x_v \le \frac{1}{2}$, $h_v^- = 0$):} We get $g_{\text{rel}}(x_v) = x_v$, so $y_0 = x_v + \sum_{u \neq v} g_{\text{rel}}(x_u) \le 0$ together with $x_v \ge 0$ and $g_{\text{rel}}(x_u) \ge 0$ forces $x_v = 0$.
  \item \textbf{Active branch ($x_v \ge \frac{1}{2}$, $h_v^- = x_v - \frac{1}{2}$):} We get $g_{\text{rel}}(x_v) = 1 - x_v$, so $y_0 \le 0$ together with $x_v \le 1$ forces $x_v = 1$.
\end{itemize}
Under an LP relaxation with the output constraints, splitting $h_v^-$ in BaB therefore fixes $x_v = 0$ in one child and $x_v = 1$ in the other, matching variable branching in MILP and SAT solvers.

\section{Mechanization in \lean{}}\label{sec:lean}

Hand-written NNV complexity proofs are prone to subtle real-arithmetic bugs~\cite{salzer2023reachability}.
We formalized 1-hidden-layer networks over $[0, 1]^n$ (rational arithmetic, $\le 0$ outputs), the tent lemma, both output forms of all three reductions, the \ilp{} instance equalities, and the \reluplex{} constraint checks in \lean{}~\cite{demoura2021lean4} (\code{v4.36.0}).
The development spans 1,328 lines and 63 theorems across six files (\autoref{tab:lean}), building in a few seconds with zero warnings and zero \code{sorry}; the full code and external-checking script are publicly available~\cite{nguyen2026nnvcomplexity}.

\begin{table}[htb]
\centering
\caption{Zero-dependency \lean{} (\code{v4.36.0}) mechanization (1,328 LOC, 63 theorems, zero \code{sorry}).}
\label{tab:lean}
\footnotesize
\setlength{\tabcolsep}{5pt}
\begin{tabular}{@{}lrr>{\raggedright\arraybackslash}p{3.95in}@{}}
\toprule
\textbf{Module} & \textbf{LOC} & \textbf{Thms} & \textbf{Key Mechanized Theorems} \\
\midrule
\texttt{ReLUNNV.lean} & 453 & 26 & \texttt{tentSum\_le\_zero\_iff}, \texttt{tent\_integer}, \texttt{single\_output\_collapse}, \texttt{singleNNV\_size}, \texttt{singleNNV\_iff} \\
\texttt{ThreeSAT.lean} & 228 & 9 & \texttt{reduce3SAT\_correct}, \texttt{reduce3SATSingle\_correct}, \texttt{reduce3SATSingle\_size}, \texttt{ex1\_feasible} \\
\texttt{ZeroOneILP.lean} & 137 & 5 & \texttt{reduceILP\_correct}, \texttt{reduceILPSingle\_correct}, \texttt{reduceILPSingle\_size}, \texttt{ex2\_feasible} \\
\texttt{VertexCover.lean} & 276 & 10 & \texttt{reduceVC\_correct}, \texttt{reduceVCSingle\_correct}, \texttt{reduceVCSingle\_size}, \texttt{reduceVC\_weights\_bounded} \\
\texttt{Reluplex.lean} & 142 & 9 & \texttt{reluplex2017\_unsound}, \texttt{journal\_sound}, \texttt{journal\_needs\_small\_eps} \\
\texttt{NNVComplexity.lean} & 92 & 4 & \texttt{sat\_is\_ilp}, \texttt{sat\_single\_is\_ilp}, \texttt{vc\_multi\_is\_ilp}, \texttt{vc\_is\_ilp}, \texttt{\#print axioms} audit (32 theorems) \\
\midrule
\textbf{Total} & \textbf{1,328} & \textbf{63} & Axioms: \texttt{[propext, Classical.choice, Quot.sound]} only (zero \texttt{sorryAx}) \\
\bottomrule
\end{tabular}
\end{table}

\subsection{Key Proof-Engineering Decisions}\label{sec:lean-design}
We keep our mechanization short and auditable through four design choices:
\begin{itemize}
  \item \textbf{Zero external dependencies (\code{Rat} + \code{grind}).}
  Instead of pulling in multi-gigabyte libraries such as Mathlib to work over $\mathbb{R}$, we formalize networks over exact rationals (\code{Rat}) using only the \lean{} standard library and its built-in \code{grind} linear-arithmetic solver.
  By~\autoref{thm:in-np}, feasibility over $\mathbb{R}$ and $\mathbb{Q}$ coincide for rational-weight ReLU networks (and our tent gadget forces $\{0, 1\}^n$ anyway).
  Working over \code{Rat} therefore loses no counterexamples, and clean builds take a few seconds.
  \item \textbf{Factoring out the shared hidden layers once.}
  All three multi-output reductions share a $2n$-ReLU hidden layer placing $h_i^+ = \relu{x_i}$ at even index $2i$ and $h_i^- = \relu{x_i - \frac{1}{2}}$ at odd index $2i + 1$, evaluated once in \code{ReLUNNV.lean} via \code{tentOut\_eval} and \code{linearOut\_eval}.
  Likewise, all three single-output reductions share the compact $(n + m + 1)$-ReLU layer in \code{singleNNV} (\code{compactTent\_eval}, \code{singleNNV\_iff}), keeping the reduction modules short.
  \item \textbf{Uniform $\le 0$ output convention.}
  Every output inequality is normalized to $N(x)_o \le 0$ (rewriting $y \ge c$ as $c - y \le 0$ by negating weights and biases), so one \code{Feasible} predicate covers all three reductions.
  Negating the \vcover{} edge check $h_u^+ + h_v^+ - 1 \ge 0$ into $1 - h_u^+ - h_v^+ \le 0$ adds weight $-1$ (and $-2$ on a self-loop), which is why \code{reduceVC\_weights\_bounded} proves output weights lie in $\{-2, -1, 0, 1\}$.
  \item \textbf{Summing per-item coefficients to drop edge-case preconditions.}
  Rather than assuming distinct variables inside a \tsat{} clause or loopless graphs ($u \neq v$) in \vcover{}, \code{clauseCoeff} sums the three single-literal weights per variable and \code{edgeCoeff} sums both endpoints.
  The linear evaluation lemmas then hold unconditionally via \code{finSum\_add} and \code{finSum\_single}, handling repeated literals and self-loops automatically.
\end{itemize}

\subsection{Core Model and Reduction Modules}\label{sec:lean-modules}
We model the fragment of~\autoref{def:fnn}--\autoref{def:nnv} used by our reductions: one hidden layer, inputs in $[0, 1]^n$, rational arithmetic, and output constraints $N(x)_o \le 0$ (hardness of this fragment implies hardness of the general problem).
Each network is represented by the record type \code{FNN1 n h m}, indexed by input dimension \code{n}, hidden width \code{h}, and output dimension \code{m}.
The record stores rational weights \code{w1}, \code{w2} and biases \code{b1}, \code{b2}, evaluated using \code{relu x := if 0 <= x then x else 0} and exact finite sums \code{finSum}:

\noindent
\begin{minipage}{\linewidth}
\begin{lstlisting}
structure FNN1 (n h m : Nat) where
  w1 : Fin h → Fin n → Rat;  b1 : Fin h → Rat
  w2 : Fin m → Fin h → Rat;  b2 : Fin m → Rat

def Feasible (inst : NNVInstance) : Prop :=
  ∃ x : Fin inst.n → Rat, InUnitBox x ∧ ∀ o : Fin inst.m, inst.net.eval x o ≤ 0

theorem tentSum_le_zero_iff {n : Nat} {x : Fin n → Rat} (hbox : InUnitBox x) :
    finSum (fun i => tent (x i)) ≤ 0 ↔ ∀ i, x i = 0 ∨ x i = 1
\end{lstlisting}
\end{minipage}

\noindent
\code{ReLUNNV.lean} (453 LOC, 26 theorems) also proves the single-output equivalence~\autoref{eq:single-out} of~\autoref{cor:single-out} as \code{single\_output\_collapse}.
It also defines the compact single-output network \code{singleNNV} for any $m$ affine constraints, sharing one pass-through sum neuron $\relu{\sum_i x_i}$.
The theorem \code{singleNNV\_size} proves that it uses $n + m + 1$ ReLUs and one output, and \code{singleNNV\_iff} proves it equivalent to the multi-output network.
Building on these shared evaluators, each reduction lives in a separate module:
{\emergencystretch=2em
\begin{itemize}
  \item \textbf{Reduction I: \tsat{} (\code{ThreeSAT.lean}, 228 LOC, 9 theorems).}
  Defines \code{Literal}, \code{Clause3}, \code{Formula3SAT}, and \code{Satisfiable3SAT} over Boolean assignments (\code{Fin n} $\to$ \code{Bool}).
  It proves \code{reduce3SAT\_correct}, \code{reduce3SAT\_size}, \code{reduce3SATSingle\_correct}, and \code{reduce3SATSingle\_size} ($n + k + 1$ ReLUs), and verifies \code{ex1\_feasible} (\autoref{ex:3sat}).
  \item \textbf{Reduction II: \ilp{} (\code{ZeroOneILP.lean}, 137 LOC, 5 theorems).}
  Defines \code{ILPInstance} and \code{FeasibleILP}; because rows of $A$ plug directly into \code{linearOutW} with no literal translation, this is the shortest of the three reduction modules.
  It proves \code{reduceILP\_correct}, \code{reduceILP\_size}, \code{reduceILPSingle\_correct}, \code{reduceILPSingle\_size} ($n + m + 1$ ReLUs), and \code{ex2\_feasible} (\autoref{ex:ilp}).
  \item \textbf{Reduction III: \vcover{} (\code{VertexCover.lean}, 276 LOC, 10 theorems).}
  Models graphs via \code{Graph n m} and counts cover size in \code{Nat} via \code{finCount}, bridged to rational sums by \code{finCount\_eq\_finSum}.
  It proves \code{reduceVC\_correct}, \code{reduceVC\_size}, \code{reduceVCSingle\_correct}, \code{reduceVCSingle\_size} ($n + m + 2$ ReLUs), and constant weight bounds in $\{-2, -1, 0, 1\}$ for both output forms (\code{reduceVC\_weights\_bounded}, \code{reduceVCSingle\_weights\_bounded}).
  It also verifies both \code{ex3\_feasible\_k2} ($k = 2$) and \code{ex3\_infeasible\_k1} ($k = 1$) on the diamond graph of~\autoref{ex:vc}.
  \item \textbf{Instance equalities (\code{NNVComplexity.lean}, 92 LOC, 4 theorems).}
  Proves \code{sat\_is\_ilp}, \code{sat\_single\_is\_ilp}, \code{vc\_multi\_is\_ilp}, and \code{vc\_is\_ilp}, confirming that our \tsat{} and \vcover{} networks are exact instances of \code{reduceILP} and \code{reduceILPSingle} in both multi-output and single-output forms.
\end{itemize}
}

\subsection{Checking the \reluplex{} Discretization in \lean{}}\label{sec:lean-reluplex}
To check the discretization flaw identified by S\"alzer and Lange~\cite{salzer2021reachability,salzer2023reachability} and test the journal repair mechanically, we encoded the \reluplex{} variable-gadget and clause-sum constraints over exact rationals in a separate module, \code{Reluplex.lean} (142 LOC, 9 theorems, reusing the 3-SAT definitions from \code{ThreeSAT.lean}).
For any $0 < \epsilon < \frac{1}{2}$, \code{reluplexGadget\_accepts\_box} proves that the 2017 range $[0, \epsilon]$ accepts every $x \in [0, 1]$, and \code{reluplex\_accepts\_every\_formula} proves that the all-$0.5$ input satisfies \code{ReluplexAccepts} on every 3-CNF formula.
Combining this with an unsatisfiable eight-clause formula (\code{allClauses\_unsat}), \code{reluplex2017\_unsound} refutes the reverse direction of the 2017 constraints for every $0 < \epsilon < \frac{1}{2}$, confirming concretely that this flaw would have blocked a \lean{} proof:

\noindent
\begin{minipage}{\linewidth}
\begin{lstlisting}
def reluplexGadget (e x : Rat) : Rat :=
  relu (e - x) + relu (x - 1 + e)

def reluplexClause {n : Nat} (x : Fin n → Rat) (c : Clause3 n) : Rat :=
  1 - relu (1 - (litVal c.l1 x + litVal c.l2 x + litVal c.l3 x))

def ReluplexAccepts {n k : Nat} (Φ : Formula3SAT n k) (e : Rat) (x : Fin n → Rat) : Prop :=
  InUnitBox x ∧ (∀ i, 0 ≤ reluplexGadget e (x i) ∧ reluplexGadget e (x i) ≤ e) ∧
  k * (1 - e) ≤ finSum (fun j => reluplexClause x (Φ j)) ∧
  finSum (fun j => reluplexClause x (Φ j)) ≤ k

theorem reluplex2017_unsound {e : Rat} (he : 0 < e) (hs : e < 1 / 2) :
    ¬ ∀ (n k : Nat) (Φ : Formula3SAT n k), (∃ x, ReluplexAccepts Φ e x) → Satisfiable3SAT Φ

theorem reluplexGadget_journal_iff {e x : Rat} (he : 0 < e) (hs : e < 1 / 2)
    (h0 : 0 ≤ x) (h1 : x ≤ 1) :
    (e / 2 ≤ reluplexGadget e x ∧ reluplexGadget e x ≤ e) ↔ (x ≤ e / 2 ∨ 1 - e / 2 ≤ x)

theorem journal_sound {n k : Nat} (Φ : Formula3SAT n k) {e : Rat} (he : 0 < e) (hs : e < 1 / 2)
    (hk : e * (k + 3) < 1) (h : ∃ x, JournalAccepts Φ e x) : Satisfiable3SAT Φ

theorem journal_needs_small_eps : ∃ x, JournalAccepts allClauses (2 / 5) x
\end{lstlisting}
\end{minipage}

\noindent
Tightening the variable-gadget range to $[\frac{\epsilon}{2}, \epsilon]$ (\code{JournalAccepts}, matching the 2022 journal gadget~\cite{katz2022reluplex}) forces every input $x_i$ within $\frac{\epsilon}{2}$ of $0$ or $1$ (\code{reluplexGadget\_journal\_iff}).
However, \code{journal\_needs\_small\_eps} shows that this range alone is not enough when paired with the 2017 clause-sum range $[k(1 - \epsilon), k]$.
For example, at $\epsilon = \frac{2}{5}$ and $x = (0, 0, 0)$, seven of the eight clauses of \code{allClauses} output $1$ and $7 \in [4.8, 8]$, so the constraints accept an unsatisfiable formula.
Adding the small-$\epsilon$ bound $\epsilon(k + 3) < 1$ restores soundness (\code{journal\_sound}).

These theorems check the rational gadget and clause-sum constraints directly and do not formalize the full multi-layer \reluplex{} network or the $\NP$-membership sketch of Katz et al.
Still, checking both directions in \lean{} mechanically blocks the known 2017 phantom-solution bug and confirms that the assumed bound $\epsilon(k + 3) < 1$ is sufficient for soundness (though not tight: since a falsified clause outputs at most $\frac{3}{2}\epsilon$, $\epsilon(k + \frac{3}{2}) < 1$ already suffices).

\subsection{Verification Trust and Scope}\label{sec:lean-scope}
Running \code{\#print axioms} in \code{NNVComplexity.lean} confirms that all 32 audited theorems and worked examples use only \lean{}'s three standard axioms (\code{propext}, \code{Classical.choice}, and \code{Quot.sound}), with zero \code{sorryAx} and zero custom axioms.
To reduce reliance on \lean{}'s C++ kernel, our script \code{lean/check\_external.sh} exports the full proof closure of all 32 audited theorems via \code{lean4export} (\code{v4.36.0-rc1}) and re-checks it from scratch with two independent external typecheckers: \code{lean4lean}~\cite{carneiro2024lean4lean} (written in \lean{}, 4,309 declarations in $\sim$3.0\,s) and \code{nanoda}~\cite{bailey2026nanoda} (written in Rust, 4,693 declarations in $\sim$0.5\,s, enforcing the same three-axiom allowlist).
Both external checkers pass with zero typechecking errors.

In scope, our mechanization covers the NNV-specific core (feasibility equivalences, explicit network dimensions, \vcover{} weight bounds, and \reluplex{} constraint checks) where subtle arithmetic and encoding bugs arise~\cite{salzer2023reachability}.
It does not formalize $\NP$ membership (\autoref{thm:in-np}), multi-hidden-layer networks, or bit-length and running-time bounds, since general complexity infrastructure such as Khachiyan's ellipsoid LP solver and Turing-machine step counts is orthogonal to NNV.
Because our reductions are explicit, computable functions, they can plug straight into a \lean{} complexity library such as \cslib{}~\cite{barrett2026cslib} without changing our proofs.

\section{Related Work}\label{sec:related}

\paragraph{Complexity of Neural Network Verification}
Katz et al.~\cite{katz2017reluplex} gave the first widely cited $\NP$-completeness proof for ReLU NNV via \tsat{}, and the journal version~\cite{katz2022reluplex} repaired its variable gadget while keeping the original $\NP$-membership sketch.
S\"alzer and Lange~\cite{salzer2021reachability,salzer2023reachability} uncovered discretization flaws in both Katz et al.~\cite{katz2017reluplex} and Ruan et al.~\cite{ruan2018reachability}, repaired the $\NP$-membership and \tsat{} proofs, and proved $\NP$-hardness for networks with one hidden layer and one output (Theorem~4.1, $2n + k$ ReLUs) and for eight-layer networks with parameters in $\{-c, 0, d\}$ (Theorem~4.7).

Other studies examine related verification settings.
Weng et al.~\cite{weng2018towards} reduced from \textsc{Set-Cover} to prove $(1 - o(1)) \ln n$ inapproximability of minimum $\ell_1$ adversarial distortion.
Henzinger et al.~\cite{henzinger2021scalable} proved $\mathsf{PSPACE}$-hardness for bit-exact verification of quantized neural networks under bit-vector specifications, whereas Alsmann, Lange, and S\"alzer~\cite{alsmann2026complexity} showed that fixed-precision quantized feedforward verification stays $\NP$-complete under both LP and bit-vector specifications.

Froese, Grillo, and Skutella~\cite{froese2024complexity} studied ReLU network injectivity and verification, proving $\mathsf{coNP}$-completeness for injectivity.
For transformer encoders, S\"alzer, Alsmann, and Lange~\cite{salzer2024transformer} proved that satisfiability is undecidable in general, and $\mathsf{NEXPTIME}$-hard in some fixed-width quantized scenarios while solvable in $\mathsf{NEXPTIME}$ in others.
On the algorithmic side, MILP encodings~\cite{tjeng2019evaluating}, abstract interpretation~\cite{singh2019abstract}, and Branch-and-Bound verifiers such as \crown{}~\cite{wang2021beta} and \tool{}~\cite{duong2025neuralsat} tackle this complexity barrier in practice.

\paragraph{Mechanized Neural Networks and Complexity}
Prior theorem-prover work on neural networks focuses on semantics and certified inference rather than worst-case complexity: Aleksandrov and V\"ollinger~\cite{aleksandrov2023formalizing} formalized piecewise affine activations in Coq, Brucker and Stell~\cite{brucker2025neural} formalized feedforward networks in Isabelle/HOL, and George et al.~\cite{george2026torchlean} developed \textsc{TorchLean} in \lean{} for floating-point semantics and verified bound propagation.
Separately, mechanized complexity theory has formalized Cook--Levin in Coq~\cite{gaher2021mechanising} and Karp reductions in Isabelle/HOL~\cite{wimmer2021poly}.
To our knowledge, our formalization provides the first mechanized correctness proofs of $\NP$-hardness reductions for NNV.

\paragraph{Positioning}
Our multi-output \tsat{} reduction adapts S\"alzer and Lange's Theorem~4.2 to $[0, 1]^n$ with pure ReLU hidden neurons (one unstable ReLU per variable instead of two), and our compact single-output collapse (\autoref{cor:single-out}) reduces the width from $2n + k$ to $n + k + 1$ ReLUs.
Unlike prior single-reduction treatments, we frame \tsat{} and \vcover{} as concrete instances of one \ilp{} construction, analyze triangle LP relaxations and LP-guided ReLU branching on the tent gadget, and verify all reductions and \reluplex{} constraint checks in \lean{}.

\section{Conclusion}\label{sec:conclusion}

In all three constructions, hardness enters only through the tent gadget.
In other words, without binary enforcement, every instance reduces to a plain linear program.
Framing \tsat{} and \vcover{} as explicit instances of the \ilp{} construction shows how one 1-hidden-layer network connects \nnvprob{} to SAT/SMT case splitting, MILP integrality gaps, and triangle LP relaxations in BaB verifiers.
Moreover, sharing a single pass-through sum neuron trims the single-output hidden width to $n + m + 1$ ReLUs.

Mechanizing these reductions in zero-dependency \lean{} proved both lightweight and practical for checking real-arithmetic encodings.
In particular, it refutes the 2017 \reluplex{} constraints and confirms the $\epsilon(k + 3) < 1$ soundness bound for the repaired variable gadget.
Natural next steps include extending this mechanization to non-ReLU activations (e.g., sigmoid, GeLU) and decidable fixed-width quantized fragments of transformer encoders~\cite{salzer2024transformer}.

\paragraph{Acknowledgments}
We thank members of the \href{https://roars.dev}{ROARS Lab} (\url{https://roars.dev}) at George Mason University for helpful discussions and feedback on this work.

\paragraph{Disclosure of LLM Assistance}
Large language models (LLMs) were used as a writing and coding assistant (prose drafting and editing, LaTeX/TikZ formatting, and \lean{} proof scripting) under the author's direction.
All 32 audited theorems (covering correctness and sizes for both output forms of all three reductions, the \vcover{} weight bounds, the \ilp{} instance equalities, the \reluplex{} constraint checks, and the worked examples) are independently verified by the \lean{} kernel, \code{lean4lean}, and \code{nanoda} with zero \code{sorry} (\autoref{sec:lean}).

{\footnotesize
\bibliographystyle{abbrv}
\bibliography{paper}

\begin{thebibliography}{10}

\bibitem{aleksandrov2023formalizing}
A.~Aleksandrov and K.~V{\"o}llinger.
\newblock Formalizing piecewise affine activation functions of neural networks
  in {Coq}, 2023.
\newblock arXiv:2301.12893.

\bibitem{alsmann2026complexity}
E.~Alsmann, M.~Lange, and M.~S{\"a}lzer.
\newblock The complexity of verifying feedforward neural networks in quantised
  settings, 2026.
\newblock arXiv:2605.29537.

\bibitem{bailey2026nanoda}
C.~Bailey.
\newblock \texttt{nanoda\_lib}: An external type checker for {Lean} 4.
\newblock \url{https://github.com/ammkrn/nanoda_lib}, 2026.

\bibitem{barrett2026cslib}
C.~Barrett, S.~Chaudhuri, F.~Montesi, J.~Grundy, P.~Kohli, L.~de~Moura,
  A.~Rademaker, and S.~Yingchareonthawornchai.
\newblock {CSLib}: The {Lean} computer science library, 2026.
\newblock arXiv:2602.04846.

\bibitem{brucker2025neural}
A.~D. Brucker and A.~Stell.
\newblock Formalizing neural networks.
\newblock {\em Archive of Formal Proofs}, 2025.

\bibitem{carneiro2024lean4lean}
M.~Carneiro.
\newblock {Lean4Lean}: Verifying a typechecker for {Lean}, in {Lean}, 2024.
\newblock arXiv:2403.14064.

\bibitem{cook1971complexity}
S.~A. Cook.
\newblock The complexity of theorem-proving procedures.
\newblock In {\em Proceedings of the 3rd Annual ACM Symposium on Theory of
  Computing (STOC)}, pages 151--158. ACM, 1971.

\bibitem{demoura2021lean4}
L.~de~Moura and S.~Ullrich.
\newblock The {Lean} 4 theorem prover and programming language.
\newblock In {\em International Conference on Automated Deduction (CADE)},
  pages 625--635. Springer, 2021.

\bibitem{duong2025neuralsat}
H.~Duong, D.~Xu, T.~Nguyen, and M.~B. Dwyer.
\newblock {NeuralSAT}: A high-performance verification tool for deep neural
  networks.
\newblock In {\em International Conference on Computer Aided Verification
  (CAV)}. Springer, 2025.

\bibitem{froese2024complexity}
V.~Froese, M.~Grillo, and M.~Skutella.
\newblock Complexity of injectivity and verification of {ReLU} neural networks,
  2024.
\newblock arXiv:2405.19805.

\bibitem{gaher2021mechanising}
L.~G{\"a}her and F.~Kunze.
\newblock Mechanising complexity theory: The {Cook}--{Levin} theorem in {Coq}.
\newblock In {\em International Conference on Interactive Theorem Proving
  (ITP)}, pages 20:1--20:18, 2021.

\bibitem{george2026torchlean}
R.~J. George, J.~Cruden, W.~Adkisson, X.~Zhong, H.~Zhang, and A.~Anandkumar.
\newblock {TorchLean}: Formalizing neural networks in {Lean}, 2026.
\newblock arXiv:2602.22631.

\bibitem{henzinger2021scalable}
T.~A. Henzinger, M.~Lechner, and {\DJ}.~{\v{Z}}ikeli{\'c}.
\newblock Scalable verification of quantized neural networks.
\newblock In {\em Proceedings of the AAAI Conference on Artificial Intelligence
  (AAAI)}, 2021.

\bibitem{julian2016policy}
K.~D. Julian, J.~A. Lopez, J.~Brush, M.~P. Owen, and M.~J. Kochenderfer.
\newblock Policy compression for aircraft collision avoidance systems.
\newblock In {\em IEEE/AIAA 35th Digital Avionics Systems Conference (DASC)},
  pages 1--10, 2016.

\bibitem{karp1972reducibility}
R.~M. Karp.
\newblock Reducibility among combinatorial problems.
\newblock In {\em Complexity of Computer Computations}, pages 85--103. Plenum
  Press, 1972.

\bibitem{katz2017reluplex}
G.~Katz, C.~Barrett, D.~L. Dill, K.~Julian, and M.~J. Kochenderfer.
\newblock {Reluplex}: An efficient {SMT} solver for verifying deep neural
  networks.
\newblock In {\em International Conference on Computer Aided Verification
  (CAV)}, pages 97--117. Springer, 2017.

\bibitem{katz2022reluplex}
G.~Katz, C.~Barrett, D.~L. Dill, K.~Julian, and M.~J. Kochenderfer.
\newblock {Reluplex}: A calculus for reasoning about deep neural networks.
\newblock {\em Formal Methods in System Design}, 60(1):87--116, 2022.

\bibitem{kaulen2025sixth}
K.~Kaulen, T.~Ladner, S.~Bak, C.~Brix, H.~Duong, T.~Flinkow, T.~T. Johnson,
  L.~Koller, E.~Manino, T.~H. Nguyen, and H.~Wu.
\newblock The 6th international verification of neural networks competition
  ({VNN-COMP} 2025): Summary and results, 2025.
\newblock arXiv:2512.19007.

\bibitem{khachiyan1979polynomial}
L.~G. Khachiyan.
\newblock A polynomial algorithm in linear programming.
\newblock {\em Soviet Mathematics Doklady}, 20:191--194, 1979.

\bibitem{ladner2026seventh}
T.~Ladner, K.~Kaulen, S.~Bak, J.~Girard-Satabin, T.~T. Johnson, E.~Manino,
  T.~H. Nguyen, B.~Wooding, and H.~Wu.
\newblock The 7th international verification of neural networks competition
  ({VNN-COMP} 2026): Summary and results, 2026.
\newblock arXiv:2611.24114.

\bibitem{nguyen2026nnvcomplexity}
T.~Nguyen.
\newblock Lean 4 formalization of {ReLU} neural network verification
  $\mathsf{NP}$-completeness.
\newblock \url{https://github.com/dynaroars/paper_nnv_complexity}, 2026.

\bibitem{ruan2018reachability}
W.~Ruan, X.~Huang, and M.~Kwiatkowska.
\newblock Reachability analysis of deep neural networks with provable
  guarantees.
\newblock In {\em International Joint Conference on Artificial Intelligence
  (IJCAI)}, pages 2651--2659, 2018.

\bibitem{salzer2024transformer}
M.~S{\"a}lzer, E.~Alsmann, and M.~Lange.
\newblock Transformer encoder satisfiability: Complexity and impact on formal
  reasoning, 2024.
\newblock arXiv:2405.18548.

\bibitem{salzer2021reachability}
M.~S{\"a}lzer and M.~Lange.
\newblock Reachability is {NP}-complete even for the simplest neural networks.
\newblock In {\em International Conference on Reachability Problems (RP)},
  pages 149--164. Springer, 2021.

\bibitem{salzer2023reachability}
M.~S{\"a}lzer and M.~Lange.
\newblock Reachability in simple neural networks.
\newblock {\em Fundamenta Informaticae}, 189(3--4):241--259, 2023.

\bibitem{schrijver1986theory}
A.~Schrijver.
\newblock {\em Theory of Linear and Integer Programming}.
\newblock John Wiley \& Sons, 1986.

\bibitem{singh2019abstract}
G.~Singh, T.~Gehr, M.~P{\"u}schel, and M.~Vechev.
\newblock An abstract domain for certifying neural networks.
\newblock {\em Proceedings of the ACM on Programming Languages (POPL)},
  3:1--30, 2019.

\bibitem{tjeng2019evaluating}
V.~Tjeng, K.~Y. Xiao, and R.~Tedrake.
\newblock Evaluating robustness of neural networks with mixed integer
  programming.
\newblock In {\em International Conference on Learning Representations (ICLR)},
  2019.

\bibitem{wang2021beta}
S.~Wang, H.~Zhang, K.~Xu, X.~Lin, S.~Jana, C.-J. Hsieh, and J.~Z. Kolter.
\newblock Beta-{CROWN}: Efficient bound propagation with per-neuron split
  constraints for neural network robustness verification.
\newblock In {\em Advances in Neural Information Processing Systems (NeurIPS)},
  volume~34, pages 29909--29921, 2021.

\bibitem{weng2018towards}
L.~Weng, H.~Zhang, H.~Chen, Z.~Song, C.-J. Hsieh, L.~Daniel, D.~Boning, and
  I.~Dhillon.
\newblock Towards fast computation of certified robustness for {ReLU} networks.
\newblock In {\em International Conference on Machine Learning (ICML)}, pages
  5276--5285. PMLR, 2018.

\bibitem{wimmer2021poly}
S.~Wimmer et~al.
\newblock poly-reductions: Formalizing polynomial-time reductions in
  {Isabelle/HOL}.
\newblock \url{https://github.com/wimmers/poly-reductions}, 2021.

\end{thebibliography}
}

\end{document}